\pdfoutput=1
\documentclass{article}

\usepackage{microtype}
\usepackage{graphicx}
\usepackage{subcaption}
\usepackage{booktabs}
\usepackage{multirow}
\usepackage{array}
\usepackage{hyperref}
\usepackage{fontawesome5}

\usepackage[preprint]{icml2026}
\usepackage{colortbl}
\usepackage{dblfloatfix}

\usepackage{enumitem}
\setlist[itemize]{topsep=1.5pt plus 0.5pt minus 0.5pt, partopsep=0pt, itemsep=1.0pt plus 0.3pt minus 0.3pt, parsep=0pt, leftmargin=1.35em, labelsep=0.45em}
\makeatletter
\renewcommand{\paragraph}{\@startsection{paragraph}{4}{\z@}{0.2ex plus 0.1ex minus 0.1ex}{-0.8em}{\normalsize\bf}}
\makeatother

\definecolor{tblhead}{HTML}{F1F5F9}
\definecolor{tblsub}{HTML}{F8FAFC}
\definecolor{tbluntie}{HTML}{EEF6FF}
\definecolor{tblscale}{HTML}{FFF5F7}
\definecolor{subgray}{HTML}{64748B}
\definecolor{posgreen}{HTML}{059669}
\definecolor{accentblue}{HTML}{1D4ED8}

\newcommand{\nicetable}{%
  \renewcommand{\arraystretch}{1.09}%
  \setlength{\aboverulesep}{0pt}%
  \setlength{\belowrulesep}{0pt}%
  \setlength{\extrarowheight}{1.2pt}%
}

\newcommand{\tablesize}{\normalsize}

\usepackage{amsmath}
\usepackage{amssymb}
\usepackage{mathtools}
\usepackage{amsthm}

\icmltitlerunning{Does Looping Really Reduce Chain-of-Thought Length in Reasoning LLMs?}

\begin{document}

\twocolumn[
  \icmltitle{Does Looping Really Reduce Chain-of-Thought Length in Reasoning LLMs?}

  \icmlsetsymbol{corr}{\faEnvelope[regular]}

  \begin{icmlauthorlist}
    \icmlauthor{Xiaoyang Chen}{ustc,shailab}
    \icmlauthor{Zefeng He}{sjtu,shailab}
    \icmlauthor{Xinyu Zhang}{fdu,shailab}
    \icmlauthor{Yunkai Chai}{sjtu,shailab}
    \icmlauthor{Dehong Zheng}{fdu,shailab} \\
    \icmlauthor{Jingyi Yang}{fdu,shailab}
    \icmlauthor{Tong Zhu}{shailab}
    \icmlauthor{Yafu Li}{shailab}
    \icmlauthor{Yun Luo}{shailab,corr}
    \icmlauthor{Yu Cheng}{ntu,corr}
  \end{icmlauthorlist}

  \icmlaffiliation{ustc}{University of Science and Technology of China}
  \icmlaffiliation{shailab}{Shanghai Artificial Intelligence Laboratory}
  \icmlaffiliation{sjtu}{Shanghai Jiao Tong University}
  \icmlaffiliation{fdu}{Fudan University}
  \icmlaffiliation{ntu}{Nanyang Technological University}
  \icmlcorrespondingauthor{Yun Luo}{luoyun1@pjlab.org.cn}
  \icmlcorrespondingauthor{Yu Cheng}{yu.cheng@ntu.edu.sg}

  \icmlkeywords{Looped Transformer, Looped Language Models, Chain-of-Thought, Weight Sharing, Compute Scaling}

  \vskip 0.3in
]

\printAffiliationsAndNotice{\textsuperscript{\faEnvelope[regular]}Corresponding authors. }

\raggedbottom
\setlength{\parskip}{5.5pt plus 0.5pt minus 0.5pt}
{\setlength{\topsep}{4pt}\setlength{\partopsep}{0pt}%
\begin{abstract}
Looped Transformers repeatedly apply a shared block of layers per token, which inherently entails parameter reuse. Although recent looped LLMs report higher accuracy alongside shorter Chain-of-Thought (CoT) responses, prior studies do not isolate the effect of parameter reuse, leaving open whether parameter reuse itself yields these gains. Across six open-weight models under an identical long-CoT SFT setup, we test this directly by comparing weight-tied (\textbf{Shared}) pretrained looped models against their untied (\textbf{Expanded}) counterparts, alongside \textbf{Vanilla}, \textbf{Shared}-loop, and untied (\textbf{Growth}) variants on standard backbones. Our analysis observes \textbf{no accuracy gain or CoT reduction from parameter reuse alone}: when per-token computation is strictly matched, untied models outperform Shared in accuracy across all comparison pairs, produce shorter overall responses, and match or exceed its shortening on matched EOS-terminated common-correct traces. Contrary to the common intuition that parameter reuse itself shortens CoT, our results indicate that these \textbf{accuracy gains and length reductions are driven by the compute scaling} that typically accompanies looping. Further analysis of the shortened outputs shows that compute scaling reduces average CoT length primarily as a byproduct of accuracy gains, as long incorrect attempts flip into shorter correct solutions, while also yielding a smaller reduction on matched common-correct traces. Overall, parameter reuse itself yields no observed benefit beyond saving memory; rather, looping serves as a memory-efficient mechanism that delivers higher accuracy and shorter CoT through compute scaling.
\end{abstract}}

\section{Introduction}
\label{sec:intro}

\begin{figure}[t]
  \centering
  \includegraphics[width=\columnwidth]{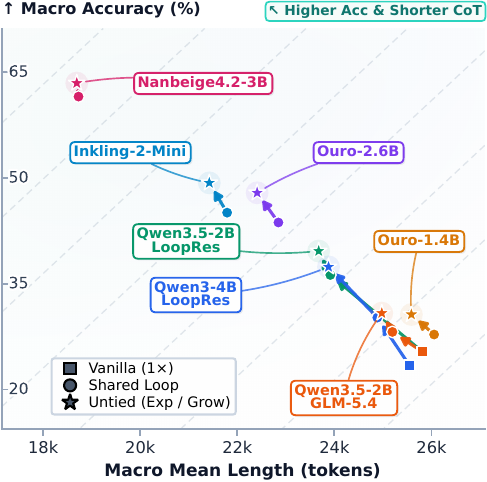}
  \caption{Accuracy--length Pareto trajectories across six base models under the unified \textbf{6-benchmark macro average}. Untied Expanded and Growth models consistently achieve higher accuracy and shorter average responses than their iso-FLOPs Shared counterparts, while Shared loop retrofits outperform single-pass Vanilla SFT.}
  \label{fig:pareto_dumbbell}
\end{figure}

Looped Transformers repeatedly execute a shared stack of layers during each token's forward pass~\citep{dehghani2019universal,csordas2024moeut,bae2025mor}, which inherently entails \textbf{parameter reuse} across recurrent passes~\citep{graves2016act,takase2023lessons}.
Recent flagship models, such as GLM-5.4~\citep{zhipu2026glm54} and MiMiMo~\citep{zeng2026mimimo}, observe that introducing recurrence improves accuracy while simultaneously reducing average response length. Specifically, GLM-5.4 produces $10\%$ to $14\%$ shorter outputs on selected reasoning suites, and MiMiMo generates $11\%$ to $36\%$ fewer tokens per turn on long-horizon tasks. These findings have fueled a widespread intuition that parameter reuse internalizes intermediate reasoning into latent computation, thereby compressing explicit Chain-of-Thought (CoT) traces~\citep{goyal2024think,hao2025coconut,saunshi2025reasoning}.

However, shorter average responses in looped models alone do not establish whether these gains actually stem from parameter reuse itself. This ambiguity raises a central question.
\begin{quote}
\textit{Does parameter reuse itself improve reasoning accuracy and shorten CoT in looped LLMs?}
\end{quote}
Answering this question rigorously requires isolating parameter reuse while controlling for pretraining data, initial base-model capability, post-training recipes, and per-token computation. Existing setups rarely satisfy these controls jointly, where small-scale from-scratch studies rely on synthetic or short-horizon tasks rather than realistic long CoT~\citep{giannou2023looped,yang2024looped,gatmiry2024can,fan2025looped}, cross-family comparisons confound differing pretraining corpora and base capabilities~\citep{geiping2025huginn,zhu2025ouro}, and comparing a non-looped backbone against its looped retrofit simultaneously alters weight tying together with effective depth and forward computation~\citep{zhao2026loopres,zhipu2026glm54,zeng2026mimimo}.

To isolate the effect of parameter reuse, we follow the post-SFT evaluation context of GLM-5.4 and MiMiMo to construct a controlled long-CoT SFT framework across six large-scale pretrained open-weight base models. For each base model, all variants start from the exact same pretrained checkpoint and undergo fine-tuning with identical data and hyperparameters, ensuring uniform pretraining distributions and initial capabilities. Specifically, we pair two complementary protocols. Method~1 unrolls weight-tied (Shared) pretrained looped models into untied (Expanded) counterparts of identical depth, while Method~2 compares a Vanilla backbone, a Shared-loop retrofit, and an untied Growth variant of identical depth on standard non-looped backbones. Together, these protocols span both near iso-parameter comparisons (Vanilla vs.\ Shared-loop retrofit) and strict iso-FLOPs comparisons (Shared vs.\ untied Expanded or Growth). By initializing each untied pass directly from the shared core weights, every iso-FLOPs pair starts SFT with identical outputs and initial base-model performance under strictly matched per-token computation.

As summarized in Figure~\ref{fig:pareto_dumbbell}, evaluating $16$ fine-tuned models across six demanding reasoning benchmarks observes no accuracy gain or CoT reduction from parameter reuse alone. When per-token computation is strictly matched under iso-FLOPs, untied models outperform their Shared counterparts in accuracy across all seven comparison pairs, yield shorter overall responses, and match or exceed Shared's shortening on matched EOS-terminated common-correct traces. Contrary to the common intuition that parameter reuse itself shortens CoT, these findings indicate that \textbf{the observed accuracy gains and length reductions are driven by the compute scaling} that typically accompanies looping. Further analysis of the shortened outputs shows that compute scaling reduces the average CoT length largely as a byproduct of accuracy gains, where flipping long incorrect attempts into shorter correct solutions accounts for $61.8\%$ to $91.9\%$ of the total drop, while also shortening matched common-correct traces by $7.7\%$ to $19.0\%$ for loop retrofits and up to $21.1\%$ for untied growth ($p < 0.004$). Overall, parameter reuse itself yields no observed benefit beyond saving memory. Instead, looping serves as a memory-efficient mechanism that delivers higher accuracy and shorter CoT through compute scaling, whereas untied depth expansion consistently achieves higher reasoning accuracy when memory permits.

Based on these findings, the contributions of this work can be summarized as follows.
\begin{itemize}
  \item \textbf{Controlled framework for isolating parameter reuse.} We establish near iso-parameter and strict iso-FLOPs post-training protocols across six open-weight base models that isolate parameter reuse from confounding factors at step-$0$ functional equivalence.
  \item \textbf{Compute scaling as the observed driver of accuracy gains and CoT shortening.} Contrary to the common intuition that parameter reuse itself compresses CoT, our experiments observe no accuracy or CoT-length benefit from parameter reuse beyond saving memory, indicating that these gains are instead driven by the compute scaling that typically accompanies looping.
  \item \textbf{Fine-grained decomposition of CoT length reduction.} By decomposing response-length changes into matched trajectory pairs, we show that compute-driven CoT shortening concentrates primarily in accuracy-driven correctness flips ($61.8\%$ to $91.9\%$ of the total drop), alongside a secondary reduction on naturally terminated common-correct traces ($7.7\%$ to $19.0\%$ for loop retrofits and up to $21.1\%$ for untied growth).
\end{itemize}

\section{Related Work}
\label{sec:related}

\paragraph{Looped Transformers and Recurrent-Depth Scaling.}
Reusing parameters across depth originates from Universal Transformers~\citep{dehghani2019universal} and ALBERT~\citep{lan2020albert}. In modern reasoning LLMs, looping decouples effective depth from parameter count~\citep{bai2019deq,saunshi2025reasoning}, offering a parameter-efficient axis to scale test-time compute through iterative computation in latent space~\citep{geiping2025huginn,zhu2025ouro}. Existing approaches fall broadly into two paradigms: (i) incorporating recurrence from scratch during pretraining, as in Huginn-3.5B~\citep{geiping2025huginn}, Ouro-1.4B/2.6B~\citep{zhu2025ouro}, Inkling-2-Mini~\citep{thinkingmachines2026inkling}, and Nanbeige4.2-3B~\citep{nanbeige2026nanbeige42}; and (ii) retrofitting standard non-looped pretrained models into recurrent architectures during continual training or post-training, as in Relaxed Recursive Transformers~\citep{bae2025relaxed}, Think-at-Hard (TaH)~\citep{fu2026tah}, LoopRes~\citep{zhao2026loopres}, and recent frontier-scale models such as GLM-5.4~\citep{zhipu2026glm54} and MiMiMo~\citep{zeng2026mimimo}.

\paragraph{Chain-of-Thought Length and Latent Reasoning.}
Explicit Chain-of-Thought (CoT) generation~\citep{wei2022cot} expands the expressive power of bounded-depth Transformers on inherently serial problems~\citep{feng2023towards,merrill2024expressive,li2024chain}, though long reasoning traces incur substantial inference latency and can suffer from redundant overthinking~\citep{chen2025overthinking,wu2025moreisless}. Motivated by reducing reliance on verbose token-level rationales through recurrent-depth latent thoughts~\citep{saunshi2025reasoning,geiping2025huginn,zhu2025ouro}, GLM-5.4~\citep{zhipu2026glm54} and MiMiMo~\citep{zeng2026mimimo} recently observed shorter average post-SFT responses alongside higher accuracy after introducing recurrence. Existing from-scratch analyses examine CoT mainly on synthetic or short-horizon tasks such as GSM8K that fall short of the complex natural-language CoT in modern reasoning LLMs. Meanwhile, post-training evaluations fail to disentangle recurrence from training data, base-model capability, and per-token compute, leaving it unclear whether observed properties stem from stronger model performance or from parameter reuse itself. By contrast, we cleanly decouple per-token compute scaling from weight sharing on identical pretrained backbones to determine whether accuracy gains and CoT shortening arise from increased computation or from parameter reuse.

\section{Preliminaries}
\label{sec:prelim}

\subsection{Looped Transformers}

Given an input token sequence $X = (x_1, \dots, x_n) \in \mathcal{V}^n$ over vocabulary $\mathcal{V}$, let $\mathrm{emb}: \mathcal{V}^n \to \mathbb{R}^{n \times d}$ denote the token embedding layer of hidden dimension $d$, $f_{\phi_\ell}: \mathbb{R}^{n \times d} \to \mathbb{R}^{n \times d}$ denote a causal Transformer layer parameterized by $\phi_\ell$, and $\mathrm{lm\_head}: \mathbb{R}^{n \times d} \to \mathbb{R}^{n \times |\mathcal{V}|}$ denote the normalized language-modeling head. A standard $L$-layer autoregressive Transformer stacks $L$ layers with distinct parameters $\{\phi_\ell\}_{\ell=1}^{L}$, computing $H^{(\ell)} = f_{\phi_\ell}(H^{(\ell-1)})$ for $\ell = 1, \dots, L$ from $H^{(0)} = \mathrm{emb}(X)$ before predicting next-token logits $\hat{Y} = \mathrm{lm\_head}(H^{(L)})$.

A Looped Transformer~\citep{dehghani2019universal,zhu2025ouro} decouples computational depth from parameter count by repeatedly applying a shared stack of causal Transformer layers $\mathcal{F}_{\theta}$ across $R$ recurrent passes within each token's forward pass. Under \emph{all-layer recurrence}~\citep{zhu2025ouro}, an $L$-layer shared stack iterates directly for $R$ passes to reach effective depth $L_{\mathrm{eff}} = R \cdot L$, feeding each pass output sequentially into the next:
\begin{equation}
\begin{aligned}
  H^{(0)} &= \mathrm{emb}(X), \quad
  H^{(r)} = \mathcal{F}_{\theta}\!\left(H^{(r-1)}\right), \\
  \hat{Y} &= \mathrm{lm\_head}\!\left(H^{(R)}\right), \quad r = 1, \dots, R.
\end{aligned}
  \label{eq:loop_all}
\end{equation}

More generally, under \emph{prelude--core--coda recurrence}, used in both from-scratch pretrained models~\citep{geiping2025huginn,thinkingmachines2026inkling} and post-training loop retrofits~\citep{zhao2026loopres,zhipu2026glm54,zeng2026mimimo}, only the middle $L_{\mathrm{core}}$-layer shared core $\mathcal{F}_{\theta}$ iterates for $R$ passes. It is bracketed by a single-pass $L_{\mathrm{pre}}$-layer \emph{prelude} $\mathcal{P}$ and $L_{\mathrm{coda}}$-layer \emph{coda} $\mathcal{D}$, yielding effective depth $L_{\mathrm{eff}} = L_{\mathrm{pre}} + R \cdot L_{\mathrm{core}} + L_{\mathrm{coda}}$:
\begin{equation}
\begin{aligned}
  H^{(0)} &= \mathcal{P}\!\left(\mathrm{emb}(X)\right), \;\;
  \hat{Y} = \mathrm{lm\_head}\!\left(\mathcal{D}(H^{(R)})\right), \\
  H^{(r)} &= \mathcal{F}_{\theta}\!\left(\mathcal{A}_r(H^{(r-1)}, H^{(0)})\right), \;\; r = 1, \dots, R,
\end{aligned}
  \label{eq:loop_pcc}
\end{equation}
where $\mathcal{A}_r$ denotes the cross-iteration module combining $H^{(r-1)}$ and, when present, $H^{(0)}$ via lightweight residual readouts, message attention, or gating.

\subsection{Chain-of-Thought (CoT)}

Chain-of-Thought (CoT) reasoning enables an autoregressive LLM to generate explicit intermediate reasoning steps before producing a final answer~\citep{wei2022cot,merrill2024expressive,li2024chain}. Given a prompt $x$, the model autoregressively samples a full response $y = (r, a)$ consisting of a reasoning trace $r = (r_1, \dots, r_T)$ of length $T = |r|$ and a final answer $a$, factorized as:
\begin{equation}
  P(r, a \mid x) = P(a \mid x, r)\!\prod_{t=1}^{T} P(r_t \mid x, r_{<t}).
  \label{eq:cot_def}
\end{equation}
In post-training SFT over a long-reasoning corpus $\mathcal{D} = \{(x_i, y_i)\}$, model parameters $\Phi$ minimize the token-averaged negative log-likelihood $\mathcal{L}_{\mathrm{SFT}}(\Phi) = -\mathbb{E}_{(x,y)\sim\mathcal{D}}[\tfrac{1}{|y|}\sum_{t=1}^{|y|}\log P_{\Phi}(y_t \mid x, y_{<t})]$ over response tokens.

\section{Methodology}
\label{sec:method}

\begin{figure*}[t]
  \centering
  \includegraphics[width=0.98\textwidth]{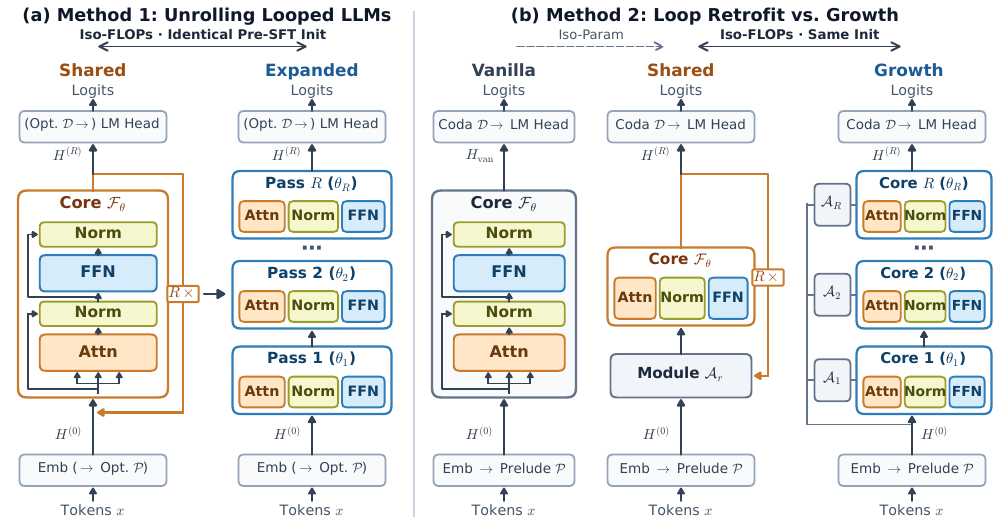}
  \caption{Overview of our two controlled post-training protocols. \textbf{(a) Method~1} unrolls pretrained looped LLMs under strict iso-FLOPs: each untied pass $\theta_1, \dots, \theta_R$ is initialized directly from the shared core weights, yielding identical pre-SFT outputs and initial base-model performance at the same per-token FLOPs across both all-layer and prelude--core--coda architectures. \textbf{(b) Method~2} compares single-pass Vanilla, near iso-parameter $R$-pass Shared loop retrofit, and strict iso-FLOPs $R$-pass Untied Growth on standard non-looped backbones using LoopRes and GLM-5.4-style cross-iteration modules $\mathcal{A}_r$.}
  \label{fig:methods}
\end{figure*}

Because looping simultaneously introduces weight sharing and additional per-token computation, disentangling their effects without pretraining confounders requires pairing \textbf{iso-parameter} and \textbf{iso-FLOPs} comparisons on identical pretrained checkpoints. We design two complementary controlled post-training protocols targeting pretrained looped LLMs in Figure~\ref{fig:methods}(a) and standard non-looped backbones in Figure~\ref{fig:methods}(b).

\subsection{Method 1: Unrolling Pretrained Looped LLMs}
{\setlength{\abovedisplayskip}{5pt plus 1pt minus 1pt}%
\setlength{\belowdisplayskip}{5pt plus 1pt minus 1pt}%
As illustrated in Figure~\ref{fig:methods}(a), consider a pretrained looped LLM with an $R$-pass shared stack $\mathcal{F}_{\theta}$. For all-layer recurrence models such as Nanbeige4.2 and Ouro following Eq.~\eqref{eq:loop_all}, starting from identical token embeddings $H_{\mathrm{sh}}^{(0)} = H_{\mathrm{exp}}^{(0)} = \mathrm{emb}(X)$ at optimization step $\tau \ge 0$, the \textbf{Shared} and \textbf{Expanded} variants recursively compute hidden states across passes $r = 1, \dots, R$:
\begin{equation}
  H_{\mathrm{sh}}^{(r)} = \mathcal{F}_{\theta^{(\tau)}}\!\bigl(H_{\mathrm{sh}}^{(r-1)}\bigr), \qquad
  H_{\mathrm{exp}}^{(r)} = \mathcal{F}_{\theta_r^{(\tau)}}\!\bigl(H_{\mathrm{exp}}^{(r-1)}\bigr),
  \label{eq:m1_fwd}
\end{equation}
before predicting next-token logits $\hat{Y} = \mathrm{lm\_head}(H^{(R)})$. For prelude--core--coda pretrained models such as Inkling-2-Mini following Eq.~\eqref{eq:loop_pcc}, single-pass $\mathcal{P}$ and $\mathcal{D}$ remain unchanged while the $R$-pass shared core $\mathcal{F}_{\theta}$ is analogously unrolled into $R$ untied stacks $\mathcal{F}_{\theta_r^{(\tau)}}$ applied to $\mathcal{A}_r(H_{\mathrm{exp}}^{(r-1)}, H^{(0)})$. While \textbf{Shared} keeps core parameters $\theta^{(\tau)}$ tied across all $R$ passes, \textbf{Expanded} initializes each pass by directly copying the shared core weights $\theta_r^{(0)} = \theta^{(0)}$, including all normalization layers, and updates them as $R$ untied parameter stacks during SFT. At $\tau = 0$, both models therefore produce identical hidden states, next-token distributions, and initial base-model performance at the exact same per-token FLOPs, as verified in Appendix Table~\ref{tab:init_audit}.

\paragraph{Gradient coupling.}
During SFT, let $G^{(r)} = (\partial H^{(r)} / \partial \theta_r)^{\!\top}\nabla_{H^{(r)}}\mathcal{L}_{\mathrm{SFT}}$ denote the gradient contribution from pass~$r$, where $\nabla_{H^{(r)}}\mathcal{L}_{\mathrm{SFT}}$ aggregates upstream gradients across passes. Weight sharing sums gradients from all $R$ passes into $\theta$, whereas unrolling updates each pass $\theta_r$ ($r = 1, \dots, R$) independently:
\begin{equation}
  \nabla_{\theta}\mathcal{L}_{\mathrm{SFT}} = \textstyle\sum_{r=1}^{R} G^{(r)}, \qquad
  \nabla_{\theta_r}\mathcal{L}_{\mathrm{SFT}} = G^{(r)}.
  \label{eq:grad_diff}
\end{equation}
Fine-tuned with identical SFT data, hyperparameters, and pre-SFT base-model outputs, Method~1 provides a strict \textbf{iso-FLOPs} comparison: both models execute identical per-token computation, differing only in whether recurrent weights remain shared across passes or unroll into $R$ untied parameter stacks.\par}

\subsection{Method 2: Loop Retrofitting vs.\ Untied Depth Growth}
{\setlength{\abovedisplayskip}{5pt plus 1pt minus 1pt}%
\setlength{\belowdisplayskip}{5pt plus 1pt minus 1pt}%
\setlength{\abovedisplayshortskip}{2.5pt plus 0.5pt minus 0.5pt}%
\setlength{\belowdisplayshortskip}{5pt plus 1pt minus 1pt}%
\setlength{\jot}{1.5pt}%
As shown in Figure~\ref{fig:methods}(b), we partition a standard $L$-layer non-looped backbone into a single-pass prelude $\mathcal{P}$, middle core stack $\mathcal{F}_{\theta}$, and single-pass coda $\mathcal{D}$, where $L = L_{\mathrm{pre}} + L_{\mathrm{core}} + L_{\mathrm{coda}}$ and $H^{(0)} = \mathcal{P}(\mathrm{emb}(X))$. From the same pretrained checkpoint, we construct three variants at optimization step $\tau \ge 0$: \textbf{Vanilla} executes the middle core once; \textbf{Shared} recursively iterates a single shared core $\theta^{(\tau)}$ for $R$ passes following Eq.~\eqref{eq:loop_pcc} with cross-iteration module $\mathcal{A}_r$, instantiated via LoopRes residual readout or GLM-5.4-style gating and cross-pass sparse attention as detailed in Appendix~\ref{app:adapt}; and \textbf{Growth} retains the exact same $\mathcal{P}$, $\mathcal{D}$, $\mathcal{A}_r$, and $R$-pass topology while cloning $\theta_r^{(0)} = \theta^{(0)}$ into $R$ untied stacks $\{\theta_r^{(\tau)}\}_{r=1}^R$ executed sequentially across passes $r = 1, \dots, R$:
\begin{equation}
\begin{aligned}
  H_{\mathrm{van}}        &= \mathcal{F}_{\theta^{(\tau)}}\!\bigl(H^{(0)}\bigr) \quad \text{(single pass)}, \\
  H_{\mathrm{sh}}^{(r)}   &= \mathcal{F}_{\theta^{(\tau)}}\!\bigl(\mathcal{A}_r(H_{\mathrm{sh}}^{(r-1)}, H^{(0)})\bigr), \\
  H_{\mathrm{grow}}^{(r)} &= \mathcal{F}_{\theta_r^{(\tau)}}\!\bigl(\mathcal{A}_r(H_{\mathrm{grow}}^{(r-1)}, H^{(0)})\bigr),
\end{aligned}
  \label{eq:m2_compare}
\end{equation}
after which Vanilla predicts $\hat{Y}_{\mathrm{van}} = \mathrm{lm\_head}(\mathcal{D}(H_{\mathrm{van}}))$, while Shared and Growth predict $\hat{Y} = \mathrm{lm\_head}(\mathcal{D}(H^{(R)}))$ from the final pass $R$. Whereas Vanilla executes a single core pass and differs in per-token FLOPs, \textbf{Shared and Growth} initialize every pass from $\theta^{(0)}$ and thus share identical pre-SFT outputs, initial base-model performance, and per-token FLOPs, differing only in gradient coupling per Eq.~\eqref{eq:grad_diff}. Consequently, Method~2 provides three clean comparisons on one non-looped backbone: \textbf{Vanilla vs.\ Shared} tests \textbf{near iso-parameter} depth scaling with $<0.5\%$ added adapter parameters, \textbf{Shared vs.\ Growth} tests shared versus untied weights under \textbf{strict iso-FLOPs}, and \textbf{Vanilla vs.\ Growth} directly measures untied depth scaling with $\mathcal{A}_r$.\par}

\begin{table*}[t]
  \caption{Method~1 accuracy (Acc, \%) across six reasoning benchmarks and 6-benchmark \textbf{macro averages} for accuracy (Avg Acc) and response length (Avg Len, in integer tokens). Subheaders indicate \texttt{avg@32} or \texttt{avg@8} sampled responses averaged per problem, totaling $8{,}720$ trajectories per model, with per-benchmark lengths in Appendix Table~\ref{tab:app_m1_len}. Bold highlights the best score per backbone; light blue shading marks Expanded models.}
  \label{tab:m1_main}
  \centering
  \tablesize
  \nicetable
  \setlength{\tabcolsep}{3.6pt}
  \begin{tabular}{llrrrrrr@{\hspace{8pt}}rr}
    \toprule
    \rowcolor{tblhead}
    & & \textbf{AIME26} & \multicolumn{3}{c}{\textbf{HMMT} {\normalfont\color{subgray}(avg@32)}} & \textbf{IMO-Ans} & \textbf{GPQA-D} & \textbf{Avg Acc} & \textbf{Avg Len} \\
    \cmidrule(lr){4-6}
    \rowcolor{tblhead}
    \multirow{-2}{*}{\textbf{Backbone}} & \multirow{-2}{*}{\textbf{Variant}} & {\color{subgray}avg@32} & \textbf{25F} & \textbf{25N} & \textbf{26F} & {\color{subgray}avg@8} & {\color{subgray}avg@8} & {\color{subgray}(Macro \%)} & {\color{subgray}(Macro)} \\
    \midrule
      & Base & 13.33 & 6.88 & 5.83 & 7.20 & 8.72 & 3.09 & 7.51 & 2,097 \\
      & Shared SFT & 73.85 & 66.77 & 64.69 & 53.60 & 38.75 & 71.59 & 61.54 & 18,730 \\
      \rowcolor{tbluntie}
      \cellcolor{white}\multirow{-3}{*}{Nanbeige4.2-3B} & Expanded SFT & \textbf{76.77} & \textbf{67.08} & \textbf{66.88} & \textbf{55.97} & \textbf{41.06} & \textbf{72.98} & \textbf{{\color{accentblue}63.46}} & \textbf{{\color{accentblue}18,694}} \\
    \midrule
      & Base & 5.73 & 2.60 & 3.33 & 2.46 & 2.84 & 13.83 & 5.13 & 30,044 \\
      & Shared SFT & 59.58 & 42.29 & 47.92 & 37.69 & 26.31 & 56.69 & 45.08 & 21,792 \\
      \rowcolor{tbluntie}
      \cellcolor{white}\multirow{-3}{*}{Inkling-2-Mini} & Expanded SFT & \textbf{66.04} & \textbf{49.79} & \textbf{53.96} & \textbf{41.10} & \textbf{28.19} & \textbf{56.76} & \textbf{{\color{accentblue}49.31}} & \textbf{{\color{accentblue}21,424}} \\
    \midrule
      & Base & 25.83 & 14.48 & 13.85 & 15.53 & 15.09 & 17.36 & 17.03 & 25,943 \\
      & Shared SFT & 38.23 & 27.81 & 29.27 & 27.46 & 17.38 & 26.64 & 27.80 & 26,056 \\
      \rowcolor{tbluntie}
      \cellcolor{white}\multirow{-3}{*}{Ouro-1.4B} & Expanded SFT & \textbf{42.19} & \textbf{29.27} & \textbf{35.94} & \textbf{29.17} & \textbf{19.09} & \textbf{28.16} & \textbf{{\color{accentblue}30.64}} & \textbf{{\color{accentblue}25,588}} \\
    \midrule
      & Base & 45.31 & 23.12 & 30.10 & 24.53 & 24.12 & 33.52 & 30.12 & 21,842 \\
      & Shared SFT & 59.17 & 48.12 & 50.83 & 36.65 & 27.25 & 40.10 & 43.69 & 22,848 \\
      \rowcolor{tbluntie}
      \cellcolor{white}\multirow{-3}{*}{Ouro-2.6B} & Expanded SFT & \textbf{64.38} & \textbf{52.71} & \textbf{56.15} & \textbf{41.86} & \textbf{29.25} & \textbf{43.06} & \textbf{{\color{accentblue}47.90}} & \textbf{{\color{accentblue}22,410}} \\
    \bottomrule
  \end{tabular}
\end{table*}

\begin{table*}[tb]
  \caption{Method~2 accuracy (Acc, \%) and 6-benchmark \textbf{macro averages} across non-looped backbones retrofitted with LoopRes or GLM-5.4-style loops versus untied Growth, with per-benchmark lengths in Appendix Table~\ref{tab:app_m2_len}. Bold marks the best score per backbone per benchmark; bold blue in the two rightmost columns highlights Growth outperforming its iso-FLOPs Shared counterpart.}
  \label{tab:m2_main}
  \centering
  \tablesize
  \nicetable
  \setlength{\tabcolsep}{4.0pt}
  \begin{tabular}{llrrrrrr@{\hspace{8pt}}rr}
    \toprule
    \rowcolor{tblhead}
    & & \textbf{AIME26} & \multicolumn{3}{c}{\textbf{HMMT} {\normalfont\color{subgray}(avg@32)}} & \textbf{IMO-Ans} & \textbf{GPQA-D} & \textbf{Avg Acc} & \textbf{Avg Len} \\
    \cmidrule(lr){4-6}
    \rowcolor{tblhead}
    \multirow{-2}{*}{\textbf{Backbone}} & \multirow{-2}{*}{\textbf{SFT Variant}} & {\color{subgray}avg@32} & \textbf{25F} & \textbf{25N} & \textbf{26F} & {\color{subgray}avg@8} & {\color{subgray}avg@8} & {\color{subgray}(Macro \%)} & {\color{subgray}(Macro)} \\
    \midrule
      & Vanilla SFT & 32.40 & 17.29 & 23.85 & 20.74 & 14.69 & 31.57 & 23.42 & 25,548 \\
      \cmidrule{2-10}
      & \multicolumn{9}{>{\columncolor{tblsub}}l}{\textit{\color{subgray}LoopRes Retrofit}} \\
      & \quad Shared SFT & 43.23 & 26.04 & 32.81 & 24.91 & 19.28 & 34.91 & 30.20 & 24,886 \\
      \rowcolor{tbluntie}
      \cellcolor{white}\multirow{-4}{*}{Qwen3-4B} & \quad Growth SFT & \textbf{51.98} & \textbf{36.98} & \textbf{42.50} & \textbf{31.82} & \textbf{22.94} & \textbf{38.13} & \textbf{{\color{accentblue}37.39}} & \textbf{{\color{accentblue}23,881}} \\
    \midrule
      & Vanilla SFT & 31.77 & 19.90 & 22.08 & 21.97 & 15.12 & 41.29 & 25.36 & 25,815 \\
      \cmidrule{2-10}
      & \multicolumn{9}{>{\columncolor{tblsub}}l}{\textit{\color{subgray}LoopRes Retrofit}} \\
      & \quad Shared SFT & 47.71 & 32.81 & 39.17 & 32.48 & 22.09 & 43.18 & 36.24 & 23,918 \\
      \rowcolor{tbluntie}
      \cellcolor{white} & \quad Growth SFT & \textbf{53.23} & \textbf{38.23} & \textbf{43.02} & \textbf{34.09} & \textbf{23.62} & \textbf{45.64} & \textbf{{\color{accentblue}39.64}} & \textbf{{\color{accentblue}23,678}} \\
      \cmidrule{2-10}
      & \multicolumn{9}{>{\columncolor{tblsub}}l}{\textit{\color{subgray}GLM-5.4-Style Retrofit}} \\
      & \quad Shared SFT & 37.71 & 22.08 & 26.98 & 23.20 & 16.91 & 42.11 & 28.16 & 25,197 \\
      \rowcolor{tbluntie}
      \cellcolor{white}\multirow{-7}{*}{Qwen3.5-2B} & \quad Growth SFT & 41.56 & 26.35 & 31.04 & 25.28 & 17.69 & 43.06 & \textbf{{\color{accentblue}30.83}} & \textbf{{\color{accentblue}24,978}} \\
    \bottomrule
  \end{tabular}
\end{table*}

\section{Experiments}
\label{sec:exp}

\subsection{Data, Training, and Evaluation Protocol}

We train on the mathematics subset of the open-source 801 SFT corpus~\citep{cai2026nosecondrun}. Because complete trajectories in this corpus natively exceed $16\text{K}$ tokens (median $\sim\!41\text{K}$), we retain all complete samples within a $32\text{K}$-token context budget, which selects the shortest native subset without truncating reasoning traces. A problem-disjoint split yields $13{,}324$ training trajectories (mean $24.4\text{K}$ tokens; full distribution and split details in Appendix~\ref{app:data}, Table~\ref{tab:dataset}).

For each base model, all variants are fine-tuned for $5$ epochs with identical hyperparameters: global batch size $128$, assistant-only cross-entropy loss, AdamW with zero weight decay and gradient clipping $1.0$, peak learning rate $4\times 10^{-5}$ with $10$-step linear warmup and cosine decay to $4\times 10^{-6}$, seed $42$, and FP32 master weights with BF16 mixed precision; model-specific architectural and training details appear in Appendix~\ref{app:adapt}. Following GLM-5.4~\citep{zhipu2026glm54} and MiMiMo~\citep{zeng2026mimimo}, which report shorter responses after supervised fine-tuning, we evaluate accuracy and CoT length at the post-SFT checkpoint, with training loss curves reported in Appendix Figure~\ref{fig:app_loss}.

We evaluate the epoch-$5$ checkpoint with $\mathrm{temperature}=1.0$, $\mathrm{top\text{-}p}=0.7$, and a $32{,}768$-token generation limit across five competition math benchmarks from MathArena~\citep{balunovic2025matharena,balunovic2026matharena} and IMO-AnswerBench~\citep{luong2025imobench}, namely AIME26, HMMT Feb~2025, HMMT Nov~2025, HMMT Feb~2026, and IMO-AnswerBench, together with the out-of-domain graduate science benchmark GPQA-Diamond~\citep{rein2024gpqa}. Sampling $32$ responses per problem across the $123$ AIME and HMMT problems and $8$ responses per problem across the $400$ IMO-AnswerBench and $198$ GPQA-Diamond problems yields $8{,}720$ trajectories across $721$ unique problems per model. Math benchmarks are graded with \texttt{math-verify 0.8.0}, while GPQA-Diamond uses open-ended generation with exact matching on the final \texttt{\textbackslash boxed\{\}} choice letter; grading rules and strict-scoring sensitivity checks appear in Appendix~\ref{app:trunc_loss}.

\paragraph{Single unified metric across the paper.}
Because repeat counts and problem counts differ across suites, \textbf{every} aggregate table, decomposition, and figure in this paper uses a single \textbf{6-benchmark equal-weighted macro average}, assigning each trajectory $i$ from benchmark $b$ normalized weight $w_i = \tfrac{1}{6 N_b}$ where $N_b$ is the trajectory count of benchmark $b$ and $\sum_{i=1}^N w_i = 1$. Each benchmark receives weight $1/6$, every unique problem within a benchmark receives equal weight $1/Q_b$, and every decomposition identity aligns exactly with Tables~\ref{tab:m1_main}--\ref{tab:m2_main}.

\subsection{Backbones and Main Results}

\paragraph{Method 1: Unrolling pretrained looped LLMs.}
Table~\ref{tab:m1_main} reports results for four open-weight pretrained looped backbones under the iso-FLOPs protocol of Figure~\ref{fig:methods}(a): \textbf{Nanbeige4.2-3B-Base}~\citep{nanbeige2026nanbeige42}, \textbf{Inkling-2-Mini-Base}~\citep{thinkingmachines2026inkling}, \textbf{Ouro-1.4B-Base}, and \textbf{Ouro-2.6B-Base}~\citep{zhu2025ouro}. Layer configurations appear in Appendix~\ref{app:adapt}, and zero-shot GPQA-Diamond format diagnostics for raw base checkpoints appear in Appendix~\ref{app:gpqa_base}.

\paragraph{Method 2: Loop retrofitting vs.\ untied growth.}
Table~\ref{tab:m2_main} reports results for \textbf{LoopRes}~\citep{zhao2026loopres} on \textbf{Qwen3-4B-Base}~\citep{yang2025qwen3}, and for both \textbf{LoopRes} and a \textbf{GLM-5.4-style} two-pass retrofit~\citep{zhipu2026glm54} on \textbf{Qwen3.5-2B-Base}~\citep{qwen2026qwen35}, contrasting Vanilla, Shared, and Growth variants; architectural splits and cross-iteration modules are detailed in Appendix~\ref{app:adapt}.

\section{Analysis}
\label{sec:analysis}

\subsection{Isolating Parameter Reuse Under Strict Iso-FLOPs}
\label{sec:iso_flops_analysis}

\paragraph{Untied models outperform Shared in accuracy across all pairs.}
When effective depth, per-token FLOPs, and pre-SFT base-model outputs are held identical across Shared vs.\ untied Expanded in Method~1 and Shared vs.\ untied Growth in Method~2, untied models outperform Shared in \textbf{all $7/7$ comparisons}, as shown in Tables~\ref{tab:m1_main}--\ref{tab:m2_main} and Figure~\ref{fig:pareto_dumbbell}:
\begin{itemize}
  \item \textbf{Pretrained looped models.} In Method~1, unrolling Shared into untied Expanded increases unique parameters by $1.76\times$ to $3.77\times$ at identical FLOPs and improves accuracy across all four base models and all five math benchmarks, raising 6-benchmark macro accuracy by $+1.91\%$ on Nanbeige4.2-3B, $+4.22\%$ on Inkling-2-Mini, $+2.84\%$ on Ouro-1.4B, and $+4.21\%$ on Ouro-2.6B. Notable gains include $+6.46\%$ on AIME26 and $+7.50\%$ on HMMT~25.2 for Inkling-2-Mini, and $+5.21\%$ on AIME26 for Ouro-2.6B. Expanded also improves out-of-domain GPQA-Diamond accuracy on all four base models without overfitting.
  \item \textbf{Loop-retrofitted models.} In Method~2, replacing the shared core with untied Growth layers increases unique parameters by $1.27\times$ to $1.90\times$ and improves 6-benchmark macro accuracy over Shared across all three settings: $+7.19\%$ on Qwen3-4B LoopRes, $+3.40\%$ on Qwen3.5-2B LoopRes, and $+2.67\%$ on Qwen3.5-2B GLM-5.4.
\end{itemize}

\paragraph{Untied models also yield shorter overall responses, pointing to accompanying compute scaling.}
Across the same $7/7$ strict iso-FLOPs pairs in Tables~\ref{tab:m1_main}--\ref{tab:m2_main} and Figure~\ref{fig:pareto_dumbbell}, untied models also achieve \textbf{shorter overall macro response lengths than Shared in every pair}, reducing average output length by $36$ to $1{,}005$ tokens. Meanwhile, comparing single-pass Vanilla SFT against Shared loop retrofits in Method~2 (which add $<0.5\%$ adapter parameters while scaling core computation by $1.5\times$ to $2.0\times$) reproduces the pattern reported in GLM-5.4 and MiMiMo: relative to Vanilla SFT, LoopRes Shared improves 6-benchmark macro accuracy by $+6.77\%$ on Qwen3-4B and $+10.89\%$ on Qwen3.5-2B, and GLM-5.4-style Shared gains $+2.81\%$ on Qwen3.5-2B, while macro response length drops by $663$, $1{,}897$, and $619$ tokens, respectively. Untied Growth reduces macro response length even further by $1{,}668$, $2{,}137$, and $837$ tokens relative to Vanilla. Contrary to the common intuition that parameter reuse itself shortens CoT, parameter reuse alone yields neither accuracy gains nor shorter overall outputs when per-token computation is strictly matched. Instead, these findings indicate that the accuracy gains and CoT reductions observed in looped models are driven by the \textbf{compute scaling} that typically accompanies looping.

\subsection{Where Does CoT Length Reduction Concentrate?}
\label{sec:len_analysis}

\begin{figure}[t]
  \centering
  \includegraphics[width=\columnwidth]{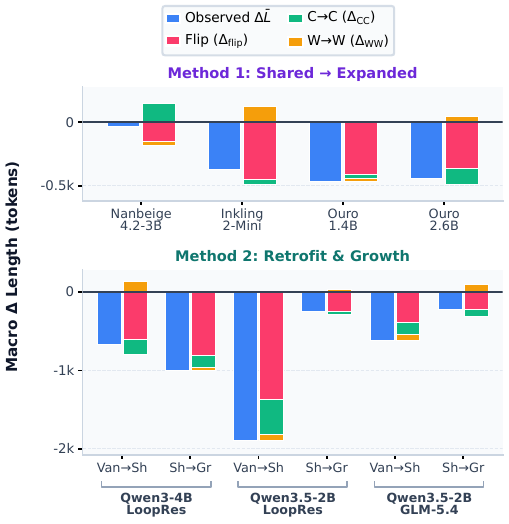}
  \caption{Paired four-quadrant length decomposition ($\Delta\bar{L} = \Delta_{\mathrm{flip}} + \Delta_{\mathrm{CC}} + \Delta_{\mathrm{WW}}$) under the unified 6-benchmark macro average across \textbf{Method~1} iso-FLOPs untying (top, zoomed scale) and \textbf{Method~2} loop retrofitting and untied growth (bottom). Correctness flips $\Delta_{\mathrm{flip}}$ account for $61.8\%$ to $91.9\%$ of compute-scaling reductions and over $80.8\%$ of net length drops across all seven iso-FLOPs pairs. Full statistics appear in Appendix Table~\ref{tab:app_quad}.}
  \label{fig:decomp_sameseed}
\end{figure}

\paragraph{Four-quadrant decomposition of response-length changes.}
To examine where the shortened CoT outputs come from while controlling for problem difficulty (since stronger models also solve harder problems requiring longer derivations), we pair all $N=8{,}720$ trajectories 1-to-1 by benchmark, question, and sample index between any two models $(A, B)$. Each pair falls into one of four cases: both correct ($\mathrm{C}\!\rightarrow\!\mathrm{C}$), both wrong ($\mathrm{W}\!\rightarrow\!\mathrm{W}$), wrong-to-correct ($\mathrm{W}\!\rightarrow\!\mathrm{C}$), or correct-to-wrong ($\mathrm{C}\!\rightarrow\!\mathrm{W}$). With macro weight $w_i = \tfrac{1}{6 N_{b(i)}}$ and paired difference $\Delta L_i = L_{B,i} - L_{A,i}$, the overall mean length change $\Delta\bar{L} = \bar{L}_B - \bar{L}_A$ decomposes into:
\begin{equation}
\begin{aligned}
  \Delta\bar{L} &= \Delta_{\mathrm{flip}} + \Delta_{\mathrm{CC}} + \Delta_{\mathrm{WW}}, \\
  \Delta_{\mathrm{flip}} &= \Delta_{\mathrm{W}\to\mathrm{C}} + \Delta_{\mathrm{C}\to\mathrm{W}}, \quad
  \Delta_q = \sum_{i \in q} w_i \Delta L_i,
\end{aligned}
  \label{eq:quad_decomp}
\end{equation}
for $q \in \{\mathrm{CC}, \mathrm{WW}, \mathrm{W}\!\to\!\mathrm{C}, \mathrm{C}\!\to\!\mathrm{W}\}$, where $\Delta_{\mathrm{flip}}$ measures the net length change from pairs whose correctness changes, and $\Delta_{\mathrm{CC}}, \Delta_{\mathrm{WW}}$ measure length changes where correctness stays the same. Because two models generate independent trajectories once their token distributions diverge, pairing by sample index aligns problem composition rather than removing sampling noise, and on problems with both $\mathrm{W}\!\to\!\mathrm{C}$ and $\mathrm{C}\!\to\!\mathrm{W}$ pairs $\Delta_{\mathrm{flip}}$ can also include minor within-problem length shifts; we therefore report $10{,}000$-resample bootstrap $95\%$ confidence intervals and two-sided $p$-values directly on matched $\mathrm{C}\!\rightarrow\!\mathrm{C}$, per-question $\mathrm{C}\!\rightarrow\!\mathrm{C}$, and non-truncated EOS-terminated common-correct pairs ($\mathrm{CC}_{\mathrm{EOS}}$).

As shown in Figure~\ref{fig:decomp_sameseed} and Appendix Table~\ref{tab:app_quad}, the observed CoT shortening concentrates primarily in \textbf{accuracy-driven correctness flips ($\Delta_{\mathrm{flip}}$)}, with a smaller secondary contribution from \textbf{common-correct shortening ($\Delta_{\mathrm{CC}}$)}. Across the three Vanilla $\rightarrow$ Shared loop-retrofitting pairs, $\Delta_{\mathrm{flip}}$ accounts for $90.9\%$, $72.2\%$, and $61.8\%$ of the total drop, and spans $61.8\%$ to $91.9\%$ across all six Vanilla $\rightarrow$ Shared or Growth compute-scaling pairs. Similarly, across all $7/7$ strict iso-FLOPs pairs, correctness flips account for over $80.8\%$ of the net length drop because untied models solve more problems than Shared.

\begin{figure}[t]
  \centering
  \includegraphics[width=\columnwidth]{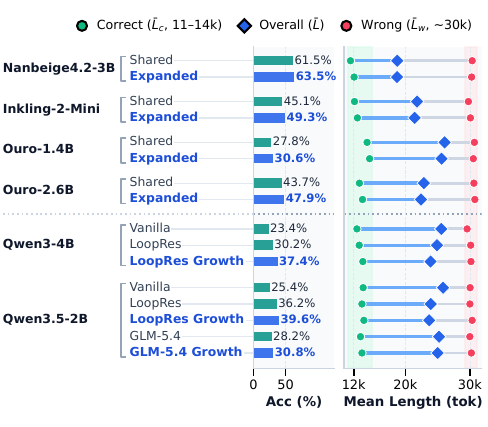}
  \caption{Macro accuracy alongside conditional correct mean $\bar{L}_c$, overall mean $\bar{L}$, and incorrect mean $\bar{L}_w$ across all $16$ fine-tuned models. Because $\bar{L}_c$ ($11.5\text{K}$--$14.4\text{K}$) is far shorter than $\bar{L}_w$ ($29.5\text{K}$--$30.7\text{K}$), rising accuracy shifts $\bar{L}$ leftward toward the shorter correct distribution.}
  \label{fig:comp_shift}
\end{figure}

\paragraph{Why correctness flips dominate overall shortening.}
Figure~\ref{fig:comp_shift} and Appendix Table~\ref{tab:app_trunc} explain why $\Delta_{\mathrm{flip}}$ accounts for most of the average length reduction: across all $16$ fine-tuned models, correct solutions average only $11.5\text{K}$ to $14.4\text{K}$ tokens, whereas incorrect responses frequently run until the 32K generation limit ($80.4\%$ to $87.2\%$ truncation) and average $29.5\text{K}$ to $30.7\text{K}$ tokens. As compute scaling improves accuracy, models convert far more long 32K-truncated failures into shorter correct solutions, saving an average of $-8.6\text{K}$ to $-10.1\text{K}$ tokens per $\mathrm{W}\!\rightarrow\!\mathrm{C}$ pair versus $+5.7\text{K}$ to $+8.2\text{K}$ tokens on the much rarer $\mathrm{C}\!\rightarrow\!\mathrm{W}$ pairs, shifting the overall mean $\bar{L}$ leftward toward the shorter correct distribution.

\begin{figure*}[t]
  \centering
  \includegraphics[width=0.96\textwidth]{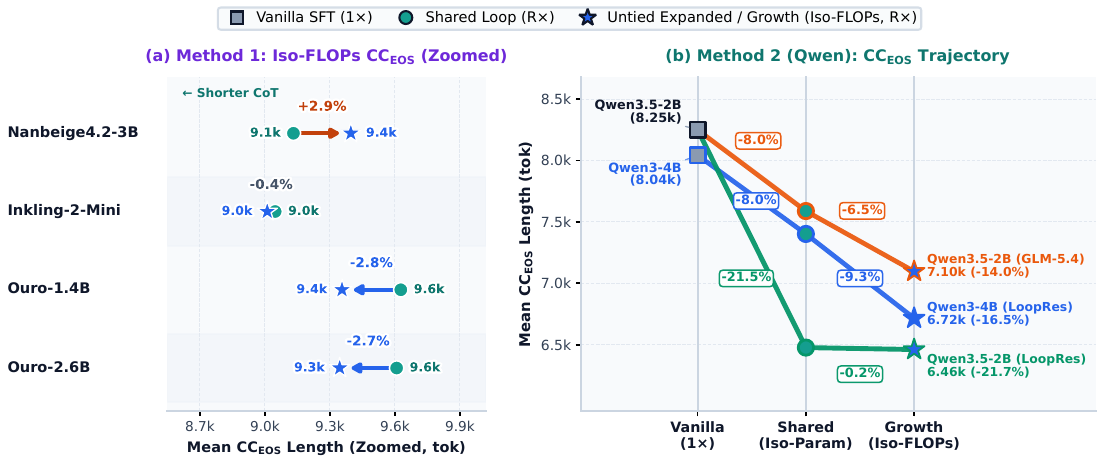}
  \caption{Mean response lengths on non-truncated, naturally EOS-terminated common-correct trajectories ($\mathrm{CC}_{\mathrm{EOS}}$) under the unified 6-benchmark macro average. \textbf{(a) Method~1}: untying pretrained looped models under strict iso-FLOPs produces near-zero $\mathrm{CC}_{\mathrm{EOS}}$ shifts ($-2.8\%$ to $+2.9\%$), with $3/4$ untied Expanded models matching or slightly shortening Shared. \textbf{(b) Method~2}: on identical per-backbone $\mathrm{CC}_{\mathrm{EOS}}$ intersections ($3$-way $n=1{,}032$ on Qwen3-4B; $5$-way $n=859$ from a shared $8.25\text{K}$ Vanilla baseline on Qwen3.5-2B), retrofitting Vanilla into Shared shortens $\mathrm{CC}_{\mathrm{EOS}}$ by $8.0\%$ to $21.5\%$, while iso-FLOPs untied Growth matches or further shortens Shared across all $3/3$ settings ($-0.2\%$ to $-9.3\%$, reaching $-14.0\%$ to $-21.7\%$ vs.\ Vanilla). Pairwise bootstrap CIs and $p$-values appear in Appendix Table~\ref{tab:app_robust}.}
  \label{fig:cceos_compare}
\end{figure*}

\paragraph{Secondary shortening on naturally solved common-correct traces.}
To isolate length changes beyond accuracy gains and 32K truncation, Figure~\ref{fig:cceos_compare} and Appendix Table~\ref{tab:app_robust} analyze matched trajectories where compared models all answer correctly and stop naturally with EOS ($\mathrm{CC}_{\mathrm{EOS}}$):
\begin{itemize}
  \item \textbf{Compute scaling shortens naturally solved traces (Figure~\ref{fig:cceos_compare}b, left).} Retrofitting a non-looped backbone into a Shared looped model still shortens explicit reasoning traces even on problems that Vanilla already solves naturally. On the shared per-backbone intersections, Vanilla $\rightarrow$ Shared reduces $\mathrm{CC}_{\mathrm{EOS}}$ length by $8.0\%$ on Qwen3-4B LoopRes ($8.04\text{K} \rightarrow 7.40\text{K}$), $8.0\%$ on Qwen3.5-2B GLM-5.4 ($8.25\text{K} \rightarrow 7.59\text{K}$), and $21.5\%$ on Qwen3.5-2B LoopRes ($8.25\text{K} \rightarrow 6.48\text{K}$), while Vanilla $\rightarrow$ Growth reduces $\mathrm{CC}_{\mathrm{EOS}}$ length by $14.0\%$ to $21.7\%$. Pairwise tests in Appendix Table~\ref{tab:app_robust} show consistent reductions across all six compute-scaling comparisons with $p \le 0.0034$ ($7.7\%$ to $19.0\%$ for Vanilla $\rightarrow$ Shared, and $12.0\%$ to $21.1\%$ for Vanilla $\rightarrow$ Growth).
  \item \textbf{Parameter reuse adds no extra $\mathrm{CC}_{\mathrm{EOS}}$ compression under iso-FLOPs (Figure~\ref{fig:cceos_compare}a and b, right).} In Method~1 (Figure~\ref{fig:cceos_compare}a), untying Shared into Expanded at identical FLOPs yields near-zero $\mathrm{CC}_{\mathrm{EOS}}$ shifts: Expanded is slightly shorter or matched in $3/4$ pairs ($-2.8\%$ on Ouro-1.4B, $-2.7\%$ on Ouro-2.6B, and $-0.4\%$ on Inkling-2-Mini) and differs by only $+2.9\%$ on Nanbeige4.2-3B ($9.1\text{K} \rightarrow 9.4\text{K}$), whose full $\mathrm{C}\!\rightarrow\!\mathrm{C}$ shift is non-significant per question ($p = 0.255$ in Appendix Table~\ref{tab:app_robust}, leaving \textbf{$0/7$ iso-FLOPs pairs with Shared significantly shorter} at the question level). In Method~2 (Figure~\ref{fig:cceos_compare}b), untying weights at fixed FLOPs does not cause CoT length to rebound toward Vanilla; instead, Growth matches or further shortens Shared across all $3/3$ settings, by $-9.3\%$ on Qwen3-4B LoopRes ($7.40\text{K} \rightarrow 6.72\text{K}$; pairwise $-7.6\%$, $p = 0.0002$), $-6.5\%$ on Qwen3.5-2B GLM-5.4 ($7.59\text{K} \rightarrow 7.10\text{K}$; pairwise $-3.7\%$), and $-0.2\%$ on Qwen3.5-2B LoopRes ($6.48\text{K} \rightarrow 6.46\text{K}$; pairwise $-1.8\%$). Across all $7/7$ iso-FLOPs pairs, $6/7$ untied models thus match or shorten $\mathrm{CC}_{\mathrm{EOS}}$ relative to Shared.
\end{itemize}
Taken together, our experiments observe no accuracy gain or CoT-shortening benefit from parameter reuse alone when per-token computation is strictly matched, indicating that both the primary flip-driven reduction and the secondary $\mathrm{CC}_{\mathrm{EOS}}$ reduction are driven by the compute scaling that typically accompanies looping. Appendix~\ref{app:trunc_loss} shows that these observations remain consistent under strict \texttt{\textbackslash boxed\{\}} and strict EOS grading.

\section{Discussion}
\label{sec:discussion}

\paragraph{Looping as a memory-efficient mechanism for compute scaling.}
Viewing our iso-parameter and iso-FLOPs comparisons together clarifies the practical role of Looped Transformers in reasoning LLMs. Because our controlled experiments observe no accuracy or CoT-length benefit from parameter reuse itself beyond saving memory, looping is best understood as a memory-efficient mechanism that delivers higher accuracy and shorter CoT through compute scaling. Under tight parameter memory budgets, reusing a shared block allows a backbone to expand effective depth by $1.5\times$ to $2.0\times$ with $<0.5\%$ added parameters, delivering higher reasoning accuracy and shorter responses both overall and on commonly solved problems via compute scaling. When memory budgets permit untied parameters at the same compute cost, however, untied Expanded and Growth models consistently achieve higher accuracy across all $7/7$ pairs alongside comparable or shorter $\mathrm{CC}_{\mathrm{EOS}}$ trajectories.

\paragraph{Limitations.}
Following GLM-5.4~\citep{zhipu2026glm54} and MiMiMo~\citep{zeng2026mimimo}, our controlled comparisons evaluate CoT length after long-reasoning SFT. How parameter reuse versus untied depth interacts with outcome-reward reinforcement learning such as GRPO~\citep{wu2025moreisless} remains an important open direction. Moreover, our study focuses on post-training decoupling of pretrained checkpoints rather than trillion-token from-scratch pretraining at matched FLOPs, and untied models increase parameter memory footprint, which must be weighed against deployment constraints.

\section{Conclusion}
\label{sec:conclusion}

We investigated whether parameter reuse itself improves reasoning accuracy and compresses explicit CoT in Looped Transformers. Using controlled long-CoT SFT across six open-weight base models and six reasoning benchmarks under a unified 6-benchmark macro average, we isolated parameter reuse by comparing weight-tied Shared models against untied Expanded and Growth counterparts at strictly matched per-token computation. Our analysis observes no accuracy gain or CoT reduction from parameter reuse alone: across all $7/7$ strict iso-FLOPs pairs, untied models outperform Shared in accuracy, produce shorter overall responses, and match or exceed Shared's shortening on matched EOS-terminated common-correct trajectories. Contrary to the common intuition that parameter reuse itself shortens CoT, these findings indicate that the observed accuracy gains and length reductions are driven by the compute scaling that typically accompanies looping. Further analysis of the shortened outputs shows that compute scaling reduces average CoT length primarily as a byproduct of accuracy gains, with correctness flips accounting for $61.8\%$ to $91.9\%$ of the total drop, alongside a secondary reduction on naturally solved common-correct traces ($7.7\%$ to $19.0\%$ for loop retrofits and $12.0\%$ to $21.1\%$ for untied growth, $p < 0.004$), with all observations remaining consistent under strict \texttt{\textbackslash boxed\{\}} and strict EOS grading. Overall, parameter reuse itself yields no observed benefit beyond saving memory; rather, looping serves as a memory-efficient mechanism that delivers higher accuracy and shorter CoT through compute scaling.

\section*{Acknowledgements}
This work was supported by the Shanghai Artificial Intelligence Laboratory. We would like to extend our special thanks to the developers and maintainers of the open-source projects, which have been critical to the implementation of this work.

\section*{Impact Statement}
We study how recurrent depth affects reasoning accuracy and Chain-of-Thought length in language models. Our findings can help researchers and practitioners weigh parameter memory against computation per token when designing or post-training reasoning models. We do not anticipate new dual-use capabilities or societal risks beyond those already associated with large language models.

\bibliography{references}
\bibliographystyle{icml2026}

\newpage
\appendix
\onecolumn

\section{Dataset Distribution and Prompt Templates}
\label{app:data}

Table~\ref{tab:dataset} summarizes the tokenized sequence-length distribution of the 801 open-source SFT math subset~\citep{cai2026nosecondrun} under our unified prompt template, together with the $L \le 32{,}768$ split. Every complete record exceeds $16\text{K}$ tokens, so retaining $L \le 32{,}768$ selects the shortest native length regime available in this dataset.

\begin{table}[h]
  \caption{Sequence-length distribution and problem-disjoint split of the 801 math SFT corpus, measured in prompt plus response tokens.}
  \label{tab:dataset}
  \centering
  \small
  \nicetable
  \setlength{\tabcolsep}{3.8pt}
  \begin{tabular}{lrrrrr}
    \toprule
    \rowcolor{tblhead}
    \textbf{Subset / Split} & \textbf{Trajectories} & \textbf{Unique Problems} & \textbf{Min Len} & \textbf{Mean Len} & \textbf{Max Len} \\
    \midrule
    All complete 801 math records (median 40,834) & 38,741 & 24,600 & 16,872 & 53,892 & 206,455 \\
    \quad Subset $L \le 16{,}384$ & 0 & 0 & --- & --- & --- \\
    \quad Retained subset $L \le 32{,}768$ (39.45\%) & 15,284 & 11,851 & 16,872 & 24,367 & 32,767 \\
    \midrule
    \quad Train split (problem-disjoint) & 13,324 & 10,339 & 16,964 & 24,353 & 32,767 \\
    \quad Validation split (problem-disjoint) & 656 & 512 & 16,872 & 24,445 & 32,748 \\
    \quad Test split (problem-disjoint) & 1,304 & 1,000 & 17,107 & 24,474 & 32,754 \\
    \bottomrule
  \end{tabular}
\end{table}

\paragraph{Training and evaluation prompt template:}
{\small
\begin{verbatim}
<|im_start|>system
Your task is to follow a systematic, thorough reasoning process before
providing the final solution. This involves analyzing, summarizing, exploring,
reassessing, and refining your thought process through multiple iterations.
Structure your response into two sections: Thought and Solution. In the
Thought section, present your reasoning using the format: "<think>\n thoughts
</think>\n". Each thought should include detailed analysis, brainstorming,
verification, and refinement of ideas. After "</think>\n" in the Solution
section, provide the final, logical, and accurate answer, clearly derived from
the exploration in the Thought section. If applicable, include the answer in
\boxed{} for closed-form results like multiple choices or mathematical
solutions.<|im_end|>
<|im_start|>user
This is the problem: Solve the following math problem step by step. The last
line of your response should be of the form Answer: $Answer (without quotes)
where $Answer is the answer to the problem.

{question}<|im_end|>
<|im_start|>assistant
\end{verbatim}
}

\section{Architectural Unrolling, Retrofitting Details, and Pre-SFT Equivalence Audit}
\label{app:init}
\label{app:adapt}

\paragraph{Method 1: Unrolling pretrained looped LLMs.}
The four pretrained looped backbones are unrolled as follows: \textbf{Nanbeige4.2-3B-Base}~\citep{nanbeige2026nanbeige42} unrolls its $R=2$ recurrent 22-layer core into $44$ untied layers; \textbf{Inkling-2-Mini-Base}~\citep{thinkingmachines2026inkling} retains its 6-layer prelude and 6-layer coda while unrolling its $R=3$ recurrent 12-layer core into $48$ untied layers in total; \textbf{Ouro-1.4B-Base}~\citep{zhu2025ouro} unrolls its $R=4$ recurrent 24-layer core into $96$ untied layers; and \textbf{Ouro-2.6B-Base}~\citep{zhu2025ouro} unrolls its $R=4$ recurrent 48-layer core into $192$ untied layers, with parameter counts summarized in Table~\ref{tab:init_audit}. All core and normalization weights are cloned prior to optimizer instantiation so pre-SFT outputs and per-token FLOPs match Shared exactly. For Inkling-2-Mini-Base, tokenized on the same $L \le 32{,}768$ split into $13{,}071$ training and $643$ validation trajectories, preliminary runs with global batch size $128$ and peak learning rate $4\times 10^{-5}$ rarely emitted the \texttt{EOS} token during inference, indicating that this larger MoE model required more optimization steps to establish reliable stopping behavior. We therefore used global batch size $32$, peak learning rate $2\times 10^{-5}$, and router learning-rate multiplier $0.5$ for both Shared and Expanded, evaluating the epoch-$5$ checkpoint at step $2{,}045$.

\paragraph{Method 2: LoopRes retrofit and untied growth.}
Following \citet{zhao2026loopres}, we split an $L$-layer non-looped backbone into a single-pass prelude, an $R=3$ recurrent core subdivided into $B=2$ contiguous blocks, and a single-pass coda: $9 / 18\times 3 / 9$ for 36-layer Qwen3-4B-Base, yielding $72$ effective layers, and $6 / 12\times 3 / 6$ for 24-layer Qwen3.5-2B-Base, yielding $48$ effective layers. Each attention and FFN sublayer inside the core reads a learnable softmax combination $\mathrm{LoopRead}_r(\mathcal{S}_r)$ over historical residual sources $\mathcal{S}_r$, comprising the prelude output, previous block output, completed blocks in the current pass, and accumulated sublayer updates. Given static source keys $k_i^{\mathrm{stat}} \sim \mathcal{N}(0, I)$ and zero-initialized loop keys $k_r^{\mathrm{loop}}$ and content keys $k_r^{\mathrm{cont}}$, each source $s_i \in \mathcal{S}_r$ receives logit $\langle k_r^{\mathrm{loop}}, k_i^{\mathrm{stat}}\rangle + \langle k_r^{\mathrm{cont}}, \mathrm{RMSNorm}(s_i)\rangle$, which produces uniform averaging at initialization, followed by a final readout into the coda. Growth keeps the exact readout topology and key dimensions while cloning the core into $R$ untied stacks prior to optimization.

\paragraph{Method 2: GLM-5.4-style two-pass retrofit and untied growth.}
Mirroring the $26 / 28 / 24$ relative layer proportions of 78-layer GLM-5.4~\citep{zhipu2026glm54}, we partition 24-layer Qwen3.5-2B-Base into prelude $[0, 8)$, two-pass core $[8, 17)$, and coda $[17, 24)$, totaling $33$ effective layers. Each pass applies an independent token-wise scalar gate $g_r = \sigma(\mathrm{Linear}_r(\mathrm{RMSNorm}_r(x)))$ with unit-initialized RMSNorm gain, $\epsilon=10^{-5}$, and zero-initialized linear weights and bias so $g_r(0)=0.5$, updating $x \leftarrow x + g_r(\hat{x} - x)$. For full-attention layers in the core, pass~$1$ selects and caches top-$64$ global causal positions by head-averaged $Q\cdot K$ dot products, and pass~$2$ reuses pass-$1$ global KV at those indices concatenated with a $128$-token local sliding window of pass-$2$ KV; Gated DeltaNet linear-attention layers keep their native recurrence with separate convolution and recurrent-state caches per pass. Growth clones the 9-layer core into two untied stacks while preserving identical gates and sparse attention.

\paragraph{Pre-SFT forward-equivalence audit.}
Table~\ref{tab:init_audit} summarizes the pre-SFT forward-equivalence audit across all seven \textbf{iso-FLOPs} pairs, comparing Shared against Expanded or Growth and confirming exact zero max-logit discrepancy at initialization.

\begin{table}[h]
  \caption{Pre-SFT forward-equivalence audit across all seven iso-FLOPs pairs. Method~2 audits full-vocabulary logits at every token position on a frozen 801 test sample, \texttt{source\_row = 25283}, on a single A100-80GB GPU with BF16 forward pass and FP32 softmax.}
  \label{tab:init_audit}
  \centering
  \small
  \nicetable
  \setlength{\tabcolsep}{3.0pt}
  \resizebox{\textwidth}{!}{%
  \begin{tabular}{llrrrr}
    \toprule
    \rowcolor{tblhead}
    \textbf{Model \& Pair} & \textbf{Audit Protocol} & \textbf{Length} & \textbf{Parameters} & \shortstack{\strut\textbf{Max}\\\textbf{Logit}} & \textbf{Max Prob / Match} \\
    \midrule
    \multicolumn{6}{>{\columncolor{tblsub}}l}{\textit{\color{subgray}Method 1: Pretrained Looped Shared vs.\ Expanded (Pre-SFT Initialization)}} \\
    Nanbeige4.2-3B & BF16 SDPA full sequence + KV decode & 488 tok & 4.170B $\rightarrow$ 7.319B & 0.0 & 0.0 / 0 \\
    Inkling-2-Mini & 8$\times$H200 BF16 full vocab (200,058) & 256 tok & 26.07B $\rightarrow$ 51.21B & 0.0 & TV = 0.0 \\
    Ouro-1.4B & vLLM 16 prompts (BF16) & 128 tok & 1.435B $\rightarrow$ 5.135B & 0.0 & 16/16 top-1 match \\
    Ouro-2.6B & vLLM 16 prompts (BF16) & 128 tok & 2.668B $\rightarrow$ 10.068B & 0.0 & 16/16 top-1 match \\
    \midrule
    \multicolumn{6}{>{\columncolor{tblsub}}l}{\textit{\color{subgray}Method 2: Shared Loop vs.\ Untied Growth (Pre-SFT Initialization; Qwen3.5 text backbone only)}} \\
    Qwen3-4B (LoopRes) & Full vocab (151,936), all pos. & 16,460 tok & 4.023B $\rightarrow$ 7.657B & 0.0 & 0.0 / 0 \\
    Qwen3.5-2B (LoopRes) & Full vocab (248,320), all pos. & 16,537 tok & 1.882B $\rightarrow$ 3.256B & 0.0 & 0.0 / 0 \\
    Qwen3.5-2B (GLM-5.4) & Full vocab (248,320), all pos. & 16,537 tok & 1.882B $\rightarrow$ 2.398B & 0.0 & 0.0 / 0 \\
    \bottomrule
  \end{tabular}%
  }
\end{table}

\section{Format Diagnostics, Per-Benchmark Lengths, and Full Decomposition}
\label{app:full_len}

\subsection{Zero-Shot GPQA-Diamond Parse Rate for Pretrained Base Checkpoints}
\label{app:gpqa_base}

In Table~\ref{tab:m1_main}, the raw pretrained checkpoints Nanbeige4.2-3B-Base, Ouro-1.4B-Base, and Inkling-2-Mini-Base score $3.09\%$, $17.36\%$, and $13.83\%$ on 4-way multiple-choice GPQA-Diamond, all below the $25\%$ random baseline. Our open-ended grading protocol requires the final \texttt{\textbackslash boxed\{\}} expression to contain the correct choice letter. Responses with no extractable answer receive no credit. Across $1{,}584$ responses per checkpoint, the extracted answer is empty in $93.1\%$ of cases for Nanbeige4.2-3B-Base, $67.7\%$ for Ouro-1.4B-Base, and $64.5\%$ for Inkling-2-Mini-Base. Conditioned on nonempty extractions, these three checkpoints achieve $44.55\%$, $53.71\%$, and $38.90\%$ accuracy, respectively, all well above random chance. After SFT, overall GPQA-Diamond accuracy for these three backbones ranges from $26.64\%$ to $72.98\%$.

\subsection{Per-Benchmark Response Lengths and Full Four-Quadrant Decomposition}

Tables~\ref{tab:app_m1_len} and~\ref{tab:app_m2_len} report per-benchmark mean response lengths alongside the 6-benchmark \textbf{macro averages} from Tables~\ref{tab:m1_main}--\ref{tab:m2_main}. Table~\ref{tab:app_quad} details the exact four-quadrant matched-pair decomposition from Eq.~\eqref{eq:quad_decomp} across all $13$ comparisons under the same unified 6-benchmark macro metric, so $\Delta\text{Acc}$ and $\Delta\bar{L}$ align directly with Tables~\ref{tab:m1_main}--\ref{tab:m2_main}, while 95\% bootstrap confidence intervals, per-question tests, and $\mathrm{CC}_{\mathrm{EOS}}$ results appear in Table~\ref{tab:app_robust}.

\begin{table}[h]
  \caption{Method~1 per-benchmark mean response lengths in integer tokens and 6-benchmark \textbf{macro averages} matching Table~\ref{tab:m1_main}. Bold marks the shorter fine-tuned variant per backbone; bold blue marks shorter macro averages.}
  \label{tab:app_m1_len}
  \centering
  \tablesize
  \nicetable
  \setlength{\tabcolsep}{5.0pt}
  \begin{tabular}{llrrrrrrr}
    \toprule
    \rowcolor{tblhead}
    & & \textbf{AIME26} & \multicolumn{3}{c}{\textbf{HMMT} {\normalfont\color{subgray}(avg@32)}} & \textbf{IMO-Ans} & \textbf{GPQA-D} & \textbf{Avg Len} \\
    \cmidrule(lr){4-6}
    \rowcolor{tblhead}
    \multirow{-2}{*}{\textbf{Backbone}} & \multirow{-2}{*}{\textbf{Variant}} & {\color{subgray}avg@32} & \textbf{25.2} & \textbf{25.11} & \textbf{26.2} & {\color{subgray}avg@8} & {\color{subgray}avg@8} & {\color{subgray}(Macro)} \\
    \midrule
      & Base & 2,026 & 2,526 & 2,336 & 2,362 & 2,956 & 374 & 2,097 \\
      & Shared SFT & 15,765 & \textbf{18,266} & 18,112 & 21,651 & 26,483 & 12,105 & 18,730 \\
      \rowcolor{tbluntie}
      \cellcolor{white}\multirow{-3}{*}{Nanbeige4.2-3B} & Expanded SFT & \textbf{15,654} & 19,442 & \textbf{17,752} & \textbf{21,452} & \textbf{26,165} & \textbf{11,700} & \textbf{{\color{accentblue}18,694}} \\
    \midrule
      & Base & 30,010 & 30,977 & 30,575 & 30,296 & 30,221 & 28,184 & 30,044 \\
      & Shared SFT & 18,910 & 23,375 & 21,800 & 23,379 & \textbf{27,905} & \textbf{15,383} & 21,792 \\
      \rowcolor{tbluntie}
      \cellcolor{white}\multirow{-3}{*}{Inkling-2-Mini} & Expanded SFT & \textbf{17,956} & \textbf{22,803} & \textbf{21,024} & \textbf{23,255} & 28,041 & 15,468 & \textbf{{\color{accentblue}21,424}} \\
    \midrule
      & Base & 23,877 & 27,082 & 28,568 & 27,481 & 27,479 & 21,168 & 25,943 \\
      & Shared SFT & 23,062 & 26,810 & 26,024 & 26,620 & \textbf{29,720} & 24,098 & 26,056 \\
      \rowcolor{tbluntie}
      \cellcolor{white}\multirow{-3}{*}{Ouro-1.4B} & Expanded SFT & \textbf{21,941} & \textbf{26,752} & \textbf{25,362} & \textbf{26,105} & 29,741 & \textbf{23,625} & \textbf{{\color{accentblue}25,588}} \\
    \midrule
      & Base & 18,969 & 24,116 & 23,203 & 24,175 & 24,198 & 16,389 & 21,842 \\
      & Shared SFT & 19,812 & 22,971 & 21,418 & 24,407 & 28,354 & 20,128 & 22,848 \\
      \rowcolor{tbluntie}
      \cellcolor{white}\multirow{-3}{*}{Ouro-2.6B} & Expanded SFT & \textbf{19,120} & \textbf{22,583} & \textbf{20,696} & \textbf{23,768} & \textbf{28,201} & \textbf{20,094} & \textbf{{\color{accentblue}22,410}} \\
    \bottomrule
  \end{tabular}
\end{table}

\begin{table}[h]
  \caption{Method~2 per-benchmark mean response lengths in integer tokens and 6-benchmark \textbf{macro averages} matching Table~\ref{tab:m2_main}. Bold marks the shortest variant per backbone per benchmark; bold blue highlights Growth shorter than Shared in each group.}
  \label{tab:app_m2_len}
  \centering
  \tablesize
  \nicetable
  \setlength{\tabcolsep}{5.2pt}
  \begin{tabular}{llrrrrrrr}
    \toprule
    \rowcolor{tblhead}
    & & \textbf{AIME26} & \multicolumn{3}{c}{\textbf{HMMT} {\normalfont\color{subgray}(avg@32)}} & \textbf{IMO-Ans} & \textbf{GPQA-D} & \textbf{Avg Len} \\
    \cmidrule(lr){4-6}
    \rowcolor{tblhead}
    \multirow{-2}{*}{\textbf{Backbone}} & \multirow{-2}{*}{\textbf{SFT Variant}} & {\color{subgray}avg@32} & \textbf{25.2} & \textbf{25.11} & \textbf{26.2} & {\color{subgray}avg@8} & {\color{subgray}avg@8} & {\color{subgray}(Macro)} \\
    \midrule
      & Vanilla SFT & 22,059 & 26,397 & 26,089 & 27,176 & 29,489 & 22,081 & 25,548 \\
      \cmidrule{2-9}
      & \multicolumn{8}{>{\columncolor{tblsub}}l}{\textit{\color{subgray}LoopRes Retrofit}} \\
      & \quad Shared SFT & 21,942 & 25,931 & 24,904 & 26,445 & 28,962 & 21,131 & 24,886 \\
      \rowcolor{tbluntie}
      \cellcolor{white}\multirow{-4}{*}{Qwen3-4B} & \quad Growth SFT & \textbf{20,152} & \textbf{25,072} & \textbf{23,284} & \textbf{25,513} & \textbf{28,710} & \textbf{20,553} & \textbf{{\color{accentblue}23,881}} \\
    \midrule
      & Vanilla SFT & 24,267 & 27,254 & 27,358 & 26,714 & 29,375 & 19,922 & 25,815 \\
      \cmidrule{2-9}
      & \multicolumn{8}{>{\columncolor{tblsub}}l}{\textit{\color{subgray}LoopRes Retrofit}} \\
      & \quad Shared SFT & 21,067 & \textbf{25,048} & 24,545 & \textbf{24,873} & 28,775 & 19,200 & 23,918 \\
      \rowcolor{tbluntie}
      \cellcolor{white} & \quad Growth SFT & \textbf{20,260} & 25,172 & \textbf{23,969} & 25,016 & \textbf{28,558} & \textbf{19,093} & \textbf{{\color{accentblue}23,678}} \\
      \cmidrule{2-9}
      & \multicolumn{8}{>{\columncolor{tblsub}}l}{\textit{\color{subgray}GLM-5.4-Style Retrofit}} \\
      & \quad Shared SFT & 22,532 & 26,872 & 26,490 & 26,245 & 29,390 & 19,650 & 25,197 \\
      \rowcolor{tbluntie}
      \cellcolor{white}\multirow{-7}{*}{Qwen3.5-2B} & \quad Growth SFT & 22,480 & 26,548 & 26,275 & 26,038 & 29,121 & 19,405 & \textbf{{\color{accentblue}24,978}} \\
    \bottomrule
  \end{tabular}
\end{table}

\begin{table}[h]
  \caption{Exact four-quadrant matched-pair decomposition across all $13$ comparisons $A \rightarrow B$ under the unified \textbf{6-benchmark equal-weighted macro average} from Eq.~\eqref{eq:quad_decomp}, in integer tokens. Abbreviations: Van = Vanilla, Sh = Shared, Exp = Expanded, Grow = Growth, LR = LoopRes, GLM = GLM-5.4. $\Delta\text{Acc}$ and $\Delta\bar{L}$ match Tables~\ref{tab:m1_main}--\ref{tab:m2_main} up to $\pm 0.01\%$ or $\pm 1$-token rounding. Middle columns report paired counts and macro-weighted within-quadrant mean length changes, with relative \% on $\mathrm{C}\!\rightarrow\!\mathrm{C}$ where bold blue indicates $95\%$ CI $<0$ and $p<0.05$ per Table~\ref{tab:app_robust}. Rightmost columns satisfy $\Delta_{\mathrm{flip}} + \Delta_{\mathrm{CC}} + \Delta_{\mathrm{WW}} = \Delta\bar{L}$. Light blue rows highlight the seven iso-FLOPs Shared $\rightarrow$ Expanded or Growth pairs.}
  \label{tab:app_quad}
  \centering
  \tablesize
  \nicetable
  \setlength{\tabcolsep}{2.6pt}
  \resizebox{\textwidth}{!}{%
  \begin{tabular}{lrrrrrrrrr}
    \toprule
    \rowcolor{tblhead}
    \textbf{Comparison ($A\!\rightarrow\!B$)} & \textbf{$\Delta\text{Acc}$} & \textbf{C$\rightarrow$C ($n$; $\Delta$, \%)} & \textbf{W$\rightarrow$W ($n$; $\Delta$)} & \textbf{W$\rightarrow$C ($n$; $\Delta$)} & \textbf{C$\rightarrow$W ($n$; $\Delta$)} & \textbf{$\Delta_{\mathrm{flip}}$} & \textbf{$\Delta_{\mathrm{CC}}$} & \textbf{$\Delta_{\mathrm{WW}}$} & \textbf{$\Delta\bar{L}$} \\
    \midrule
    \rowcolor{tbluntie}
    Nanbeige Sh $\rightarrow$ Exp & {\color{posgreen}$+1.91\%$} & 4,190 ($+273$, $+2.7\%$) & 2,915 ($-106$) & 894 ($-8{,}103$) & 721 ($+8{,}146$) & \textbf{$-152$} & $+145$ & $-30$ & $-36$ \\
    \rowcolor{tbluntie}
    Inkling Sh $\rightarrow$ Exp & {\color{posgreen}$+4.22\%$} & 2,775 ($-103$, $-1.0\%$) & 4,054 ($+295$) & 1,090 ($-8{,}486$) & 801 ($+7{,}463$) & \textbf{$-453$} & $-37$ & $+122$ & $-367$ \\
    \rowcolor{tbluntie}
    Ouro-1.4B Sh $\rightarrow$ Exp & {\color{posgreen}$+2.84\%$} & 1,472 ($-154$, $-1.4\%$) & 5,613 ($-41$) & 924 ($-9{,}033$) & 711 ($+7{,}187$) & \textbf{$-413$} & $-30$ & $-25$ & $-468$ \\
    \rowcolor{tbluntie}
    Ouro-2.6B Sh $\rightarrow$ Exp & {\color{posgreen}$+4.20\%$} & 2,656 ($-360$, \textbf{{\color{accentblue}$-3.2\%$}}) & 4,241 ($+114$) & 1,065 ($-8{,}455$) & 755 ($+8{,}343$) & \textbf{$-365$} & $-126$ & $+50$ & $-441$ \\
    \midrule
    Qwen3-4B Van $\rightarrow$ LR Sh & {\color{posgreen}$+6.77\%$} & 1,347 ($-1{,}148$, $-11.1\%$) & 5,759 ($+217$) & 1,066 ($-8{,}560$) & 548 ($+8{,}195$) & \textbf{$-602$} & $-199$ & $+138$ & $-663$ \\
    \rowcolor{tbluntie}
    Qwen3-4B LR Sh $\rightarrow$ Grow & {\color{posgreen}$+7.19\%$} & 1,803 ($-645$, \textbf{{\color{accentblue}$-5.9\%$}}) & 5,174 ($-74$) & 1,133 ($-9{,}371$) & 610 ($+7{,}320$) & \textbf{$-812$} & $-151$ & $-41$ & $-1{,}005$ \\
    Qwen3-4B Van $\rightarrow$ LR Grow & {\color{posgreen}$+13.97\%$} & 1,477 ($-1{,}559$, $-14.5\%$) & 5,366 ($+279$) & 1,459 ($-9{,}910$) & 418 ($+6{,}501$) & \textbf{$-1{,}533$} & $-297$ & $+163$ & $-1{,}668$ \\
    \midrule
    Qwen3.5-2B Van $\rightarrow$ LR Sh & {\color{posgreen}$+10.89\%$} & 1,525 ($-2{,}320$, $-20.0\%$) & 5,284 ($-137$) & 1,358 ($-10{,}115$) & 553 ($+5{,}658$) & \textbf{$-1{,}370$} & $-448$ & $-79$ & $-1{,}897$ \\
    \rowcolor{tbluntie}
    Qwen3.5-2B LR Sh $\rightarrow$ Grow & {\color{posgreen}$+3.40\%$} & 2,100 ($-134$, $-1.2\%$) & 4,807 ($+80$) & 1,030 ($-7{,}902$) & 783 ($+8{,}167$) & \textbf{$-244$} & $-37$ & $+41$ & $-240$ \\
    Qwen3.5-2B Van $\rightarrow$ LR Grow & {\color{posgreen}$+14.28\%$} & 1,594 ($-2{,}559$, $-21.5\%$) & 5,106 ($-48$) & 1,536 ($-10{,}029$) & 484 ($+6{,}916$) & \textbf{$-1{,}598$} & $-513$ & $-26$ & $-2{,}137$ \\
    Qwen3.5-2B Van $\rightarrow$ GLM Sh & {\color{posgreen}$+2.81\%$} & 1,390 ($-911$, $-8.4\%$) & 5,746 ($-123$) & 896 ($-9{,}034$) & 688 ($+7{,}437$) & \textbf{$-382$} & $-158$ & $-79$ & $-619$ \\
    \rowcolor{tbluntie}
    Qwen3.5-2B GLM Sh $\rightarrow$ Grow & {\color{posgreen}$+2.67\%$} & 1,583 ($-442$, $-4.1\%$) & 5,552 ($+154$) & 882 ($-8{,}229$) & 703 ($+8{,}173$) & \textbf{$-224$} & $-89$ & $+94$ & $-219$ \\
    Qwen3.5-2B Van $\rightarrow$ GLM Grow & {\color{posgreen}$+5.48\%$} & 1,436 ($-1{,}197$, $-10.6\%$) & 5,613 ($+111$) & 1,029 ($-9{,}490$) & 642 ($+7{,}163$) & \textbf{$-690$} & $-216$ & $+69$ & $-837$ \\
    \bottomrule
  \end{tabular}%
  }
\end{table}

\section{Truncation Diagnostics, Robustness Checks, and Training Loss Curves}
\label{app:trunc_loss}

\paragraph{Unified 6-benchmark macro truncation analysis and difficulty-selection effects.}
Consistent with Tables~\ref{tab:m1_main}--\ref{tab:m2_main} and Table~\ref{tab:app_quad}, Table~\ref{tab:app_trunc} computes 32K truncation rates and conditional response lengths using the unified \textbf{6-benchmark macro weights} $w_i = \tfrac{1}{6 N_{b(i)}}$, strictly preserving $r_{\mathrm{trunc}} = p_{\mathrm{macro}} r_{\mathrm{trunc},c} + (1 - p_{\mathrm{macro}}) r_{\mathrm{trunc},w}$ and $\bar{L}_{\mathrm{macro}} = p_{\mathrm{macro}}\bar{L}_c + (1 - p_{\mathrm{macro}})\bar{L}_w$.

Two patterns stand out. First, \textbf{incorrect-response truncation rates are consistently high at $80.4\%$ to $87.2\%$}, far exceeding correct-response truncation rates of $5.0\%$ to $11.5\%$; even among naturally EOS-terminated responses, incorrect outputs average $15.8\text{K}$ to $17.5\text{K}$ tokens on $\bar{L}_{w,\mathrm{EOS}}$, remaining much longer than correct ones at $10.3\text{K}$ to $12.0\text{K}$ tokens on $\bar{L}_{c,\mathrm{EOS}}$. This reflects typical long-CoT behavior on competition suites: solved traces terminate naturally upon finishing a derivation, whereas unsolved traces frequently continue generating until the $32{,}768$-token limit. Second, across all $7/7$ iso-FLOPs comparisons from Shared to Expanded or Growth, untied models achieve \textbf{lower overall truncation rates in all $7/7$ pairs}, yet display \textbf{higher unpaired $\bar{L}_c$ and $\bar{L}_{c,\mathrm{EOS}}$ in $7/7$ pairs}, alongside higher $\bar{L}_{w,\mathrm{EOS}}$ and slightly higher incorrect truncation in $5/7$ pairs. This apparent reversal arises from \textbf{unpaired question-difficulty selection}: stronger untied models solve additional hard problems requiring longer reasoning chains, which raises their unpaired correct mean, while moving solvable items out of the wrong set leaves harder residual errors, which raises incorrect truncation and $\bar{L}_{w,\mathrm{EOS}}$. This directly motivates the matched-pair four-quadrant decomposition of Section~\ref{sec:len_analysis}.

\paragraph{Correct-response truncation and \texttt{math-verify} grading protocol.}
The $5.0\%$--$11.5\%$ correct-response truncation rates in Table~\ref{tab:app_trunc} stem directly from benchmark grading conventions:
\begin{itemize}
  \item \textbf{GPQA-Diamond.} Under strict \texttt{\textbackslash boxed\{\}} matching, only the final balanced \texttt{\textbackslash boxed\{\dots\}} choice letter is extracted with no free-text fallback; under this strict criterion, correct-response truncation is only \textbf{$0.1\%$--$1.1\%$} across all $16$ models.
  \item \textbf{Five math benchmarks.} Using \texttt{math-verify 0.8.0} with full-text fallback on HMMT and IMO-AnswerBench, the grader first extracts the last \texttt{\textbackslash boxed\{\dots\}} for normalized string matching and symbolic equivalence checking via \texttt{verify(parse(\textbackslash boxed\{gold\}), parse(\textbackslash boxed\{ans\}))}. \textbf{When \texttt{\textbackslash boxed\{\}} is absent, or directly on full text for AIME26, the grader follows standard \texttt{math-verify} practice and falls back to \texttt{parse(text)} over the full output.}
\end{itemize}
Auditing all truncated-yet-correct math trajectories, which represent $9.5\%$ to $18.8\%$ of correct math samples across the $16$ models, reveals that \textbf{$63.4\%$ to $74.7\%$ contain no \texttt{\textbackslash boxed\{\}}}: the model derived the matching numeric or symbolic expression late in its trace before hitting the 32K limit prior to closing \texttt{</think>}, which \texttt{math-verify}'s full-text parser verified. The remaining $25.3\%$ to $36.6\%$ emitted \texttt{\textbackslash boxed\{\}} earlier and continued generating until truncation. Because identical graders apply to Shared and Expanded/Growth pairs, this protocol is symmetric across comparisons.

\begin{table}[h]
  \caption{32K truncation rates where \texttt{finish\_reason = length} (\%) and conditional response lengths in integer tokens across all $16$ fine-tuned models under the unified \textbf{6-benchmark macro average}, strictly satisfying $r_{\mathrm{trunc}} = p_{\mathrm{macro}} r_{\mathrm{trunc},c} + (1 - p_{\mathrm{macro}}) r_{\mathrm{trunc},w}$. $\bar{L}_{c,\mathrm{EOS}}$ and $\bar{L}_{w,\mathrm{EOS}}$ denote means over naturally EOS-terminated correct and incorrect responses. Light blue marks Expanded and Growth models.}
  \label{tab:app_trunc}
  \centering
  \tablesize
  \nicetable
  \setlength{\tabcolsep}{3.6pt}
  \begin{tabular}{llrrrrrrr}
    \toprule
    \rowcolor{tblhead}
    \textbf{Backbone} & \textbf{SFT Variant} & \textbf{All Trunc.} & \textbf{Cor.\ Trunc.} & \textbf{Wrg.\ Trunc.} & \textbf{$\bar{L}_c$} & \textbf{$\bar{L}_w$} & \textbf{$\bar{L}_{c,\mathrm{EOS}}$} & \textbf{$\bar{L}_{w,\mathrm{EOS}}$} \\
    \midrule
       & Shared SFT & 35.8\% & 5.0\% & 85.2\% & 11,479 & 30,335 & 10,358 & 16,339 \\
      \rowcolor{tbluntie}
      \cellcolor{white}\multirow{-2}{*}{Nanbeige4.2-3B} & Expanded SFT & 34.3\% & 5.1\% & 85.1\% & 12,042 & 30,246 & 10,936 & 15,798 \\
    \midrule
       & Shared SFT & 46.9\% & 6.2\% & 80.4\% & 12,100 & 29,747 & 10,735 & 17,361 \\
      \rowcolor{tbluntie}
      \cellcolor{white}\multirow{-2}{*}{Inkling-2-Mini} & Expanded SFT & 44.6\% & 5.7\% & 82.3\% & 12,545 & 30,060 & 11,319 & 17,449 \\
    \midrule
       & Shared SFT & 65.9\% & 11.4\% & 86.9\% & 14,050 & 30,678 & 11,652 & 16,821 \\
      \rowcolor{tbluntie}
      \cellcolor{white}\multirow{-2}{*}{Ouro-1.4B} & Expanded SFT & 63.3\% & 11.5\% & 86.2\% & 14,441 & 30,511 & 12,050 & 16,396 \\
    \midrule
       & Shared SFT & 51.9\% & 7.5\% & 86.4\% & 12,864 & 30,595 & 11,243 & 16,788 \\
      \rowcolor{tbluntie}
      \cellcolor{white}\multirow{-2}{*}{Ouro-2.6B} & Expanded SFT & 49.1\% & 7.7\% & 87.2\% & 13,341 & 30,748 & 11,721 & 16,932 \\
    \midrule
       & Vanilla SFT & 64.9\% & 9.7\% & 81.9\% & 12,470 & 29,549 & 10,333 & 16,485 \\
       & LoopRes Shared & 61.7\% & 8.7\% & 84.6\% & 12,834 & 30,099 & 10,952 & 17,210 \\
      \rowcolor{tbluntie}
      \cellcolor{white}\multirow{-3}{*}{Qwen3-4B} & LoopRes Growth & 56.5\% & 8.9\% & 84.8\% & 13,387 & 30,148 & 11,512 & 17,331 \\
    \midrule
       & Vanilla SFT & 63.2\% & 8.1\% & 81.9\% & 13,446 & 30,017 & 11,734 & 17,550 \\
       & LoopRes Shared & 55.5\% & 7.8\% & 82.6\% & 13,249 & 29,982 & 11,599 & 16,753 \\
      \rowcolor{tbluntie}
      \cellcolor{white} & LoopRes Growth & 53.9\% & 7.9\% & 84.0\% & 13,550 & 30,329 & 11,895 & 17,509 \\
       & GLM-5.4 Shared & 61.6\% & 8.3\% & 82.4\% & 13,029 & 29,967 & 11,235 & 16,812 \\
      \rowcolor{tbluntie}
      \cellcolor{white}\multirow{-5}{*}{Qwen3.5-2B} & GLM-5.4 Growth & 60.4\% & 7.8\% & 83.8\% & 13,254 & 30,203 & 11,605 & 16,953 \\
    \bottomrule
  \end{tabular}
\end{table}

\paragraph{Paired statistical significance and $\mathrm{CC}_{\mathrm{EOS}}$ closure.}
To separate systematic effects from sampling noise and test whether Table~\ref{tab:app_trunc}'s higher unpaired $\bar{L}_{c,\mathrm{EOS}}$ persists after question matching, Table~\ref{tab:app_robust} reports $10{,}000$-resample weighted bootstrap 95\% confidence intervals and two-sided $p$-values under the unified 6-benchmark macro metric across three granularities: macro-weighted trajectory pairs $\mathrm{C}\!\rightarrow\!\mathrm{C}$, per-question averages $\mathrm{PerQ}\;\mathrm{C}\!\rightarrow\!\mathrm{C}$ weighting each problem by $1/(6Q_b)$, and non-truncated matched EOS-terminated common-correct pairs $\mathrm{CC}_{\mathrm{EOS}}$:
\begin{itemize}
  \item \textbf{Compute scaling shortens $\mathrm{CC}_{\mathrm{EOS}}$ significantly across all $6/6$ pairs.} All six Method~2 compute-scaling comparisons from Vanilla to Shared or Growth show statistically significant reductions of $7.7\%$ to $21.1\%$ on $\mathrm{CC}_{\mathrm{EOS}}$ with $p \le 0.0034$, indicating that scaling per-token compute is accompanied by shorter common-correct trajectories even after excluding flips and 32K truncations.
  \item \textbf{Iso-FLOPs $\mathrm{CC}_{\mathrm{EOS}}$ closes the selection-effect loop.} Once aligned on matched $\mathrm{CC}_{\mathrm{EOS}}$, Table~\ref{tab:app_trunc}'s unpaired upward shift disappears: Qwen3-4B LoopRes Growth is significantly shorter than Shared by $-7.6\%$ ($p=0.0002$), $5/7$ iso-FLOPs pairs have $95\%$ CIs crossing $0$, and only Nanbeige4.2-3B shows a modest $+2.9\%$ difference ($p=0.007$). On full $\mathrm{C}\!\rightarrow\!\mathrm{C}$, untied models are significantly shorter in $2/7$ pairs, $4/7$ are non-significant, and at the per-question level \textbf{$0/7$ iso-FLOPs pairs show Shared significantly shorter}.
\end{itemize}

\begin{table}[h]
  \caption{Bootstrap statistical significance across all $13$ comparisons $A \rightarrow B$ under the unified 6-benchmark macro metric, using the abbreviations of Table~\ref{tab:app_quad}, on matched trajectory pairs $\mathrm{C}\!\rightarrow\!\mathrm{C}$, per-question averages $\mathrm{PerQ}\;\mathrm{C}\!\rightarrow\!\mathrm{C}$, and non-truncated matched EOS-terminated common-correct pairs $\mathrm{CC}_{\mathrm{EOS}}$. Relative changes and $95\%$ CIs are reported in \% using $10{,}000$ weighted bootstrap resamples. Light blue highlights the seven iso-FLOPs pairs; bold blue marks iso-FLOPs items with $95\%$ CI $<0$ and $p<0.05$.}
  \label{tab:app_robust}
  \centering
  \tablesize
  \nicetable
  \setlength{\tabcolsep}{3.0pt}
  \resizebox{\textwidth}{!}{%
  \begin{tabular}{lrrrrrr}
    \toprule
    \rowcolor{tblhead}
    \textbf{Comparison ($A\!\rightarrow\!B$)} & \textbf{Traj.\ C$\rightarrow$C [95\% CI]} & \textbf{$p_{\mathrm{traj}}$} & \textbf{PerQ C$\rightarrow$C [95\% CI]} & \textbf{$p_{\mathrm{perQ}}$} & \textbf{$\mathrm{CC}_{\mathrm{EOS}}$ ($n$; $\Delta$ [95\% CI])} & \textbf{$p_{\mathrm{EOS}}$} \\
    \midrule
    \rowcolor{tbluntie}
    Nanbeige Sh $\rightarrow$ Exp & $+2.7\%$ [$+0.6, +4.8$] & 0.010 & $+1.7\%$ [$-1.1, +4.7$] & 0.255 & 3,897;\; $+2.9\%$ [$+0.8, +5.1$] & 0.007 \\
    \rowcolor{tbluntie}
    Inkling Sh $\rightarrow$ Exp & $-1.0\%$ [$-3.9, +2.0$] & 0.509 & $-2.2\%$ [$-6.2, +1.8$] & 0.295 & 2,556;\; $-0.4\%$ [$-3.3, +2.6$] & 0.799 \\
    \rowcolor{tbluntie}
    Ouro-1.4B Sh $\rightarrow$ Exp & $-1.4\%$ [$-5.8, +3.3$] & 0.540 & $+2.7\%$ [$-3.4, +9.5$] & 0.418 & 1,271;\; $-2.8\%$ [$-7.3, +1.9$] & 0.239 \\
    \rowcolor{tbluntie}
    Ouro-2.6B Sh $\rightarrow$ Exp & \textbf{{\color{accentblue}$-3.2\%$ [$-6.0, -0.4$]}} & \textbf{{\color{accentblue}0.027}} & $-2.0\%$ [$-5.2, +1.3$] & 0.242 & 2,371;\; $-2.7\%$ [$-5.6, +0.2$] & 0.068 \\
    \midrule
    Qwen3-4B Van $\rightarrow$ LR Sh & $-11.1\%$ [$-15.6, -6.3$] & $<10^{-4}$ & $-6.2\%$ [$-15.4, +4.4$] & 0.231 & 1,184;\; $-7.7\%$ [$-12.5, -2.8$] & 0.003 \\
    \rowcolor{tbluntie}
    Qwen3-4B LR Sh $\rightarrow$ Grow & \textbf{{\color{accentblue}$-5.9\%$ [$-9.7, -1.9$]}} & \textbf{{\color{accentblue}0.005}} & $-4.8\%$ [$-10.0, +0.1$] & 0.056 & 1,588;\; \textbf{{\color{accentblue}$-7.6\%$ [$-11.3, -3.7$]}} & \textbf{{\color{accentblue}0.0002}} \\
    Qwen3-4B Van $\rightarrow$ LR Grow & $-14.5\%$ [$-18.7, -10.2$] & $<10^{-4}$ & $-7.2\%$ [$-14.8, +1.3$] & 0.093 & 1,281;\; $-16.0\%$ [$-20.2, -11.5$] & $<10^{-4}$ \\
    \midrule
    Qwen3.5-2B Van $\rightarrow$ LR Sh & $-20.0\%$ [$-23.8, -16.1$] & $<10^{-4}$ & $-14.3\%$ [$-20.6, -6.9$] & 0.0002 & 1,384;\; $-19.0\%$ [$-22.8, -15.0$] & $<10^{-4}$ \\
    \rowcolor{tbluntie}
    Qwen3.5-2B LR Sh $\rightarrow$ Grow & $-1.2\%$ [$-4.6, +2.2$] & 0.479 & $-0.3\%$ [$-4.7, +4.2$] & 0.911 & 1,890;\; $-1.8\%$ [$-5.2, +1.8$] & 0.335 \\
    Qwen3.5-2B Van $\rightarrow$ LR Grow & $-21.5\%$ [$-24.7, -18.2$] & $<10^{-4}$ & $-17.1\%$ [$-22.3, -11.1$] & $<10^{-4}$ & 1,440;\; $-21.1\%$ [$-24.4, -17.6$] & $<10^{-4}$ \\
    Qwen3.5-2B Van $\rightarrow$ GLM Sh & $-8.4\%$ [$-12.8, -3.9$] & 0.0004 & $-2.9\%$ [$-9.4, +3.8$] & 0.391 & 1,260;\; $-7.8\%$ [$-12.4, -3.0$] & 0.002 \\
    \rowcolor{tbluntie}
    Qwen3.5-2B GLM Sh $\rightarrow$ Grow & $-4.1\%$ [$-8.2, +0.2$] & 0.058 & $-5.8\%$ [$-12.1, +0.9$] & 0.086 & 1,424;\; $-3.7\%$ [$-8.1, +1.1$] & 0.127 \\
    Qwen3.5-2B Van $\rightarrow$ GLM Grow & $-10.6\%$ [$-14.8, -6.3$] & $<10^{-4}$ & $-9.1\%$ [$-14.6, -3.0$] & 0.004 & 1,304;\; $-12.0\%$ [$-16.2, -7.6$] & $<10^{-4}$ \\
    \bottomrule
  \end{tabular}%
  }
\end{table}

\paragraph{Strict-grading sensitivity analysis.}
To verify that \texttt{math-verify}'s full-text fallback does not affect our conclusions, we re-score all $16$ models under two stricter criteria using the same unified 6-benchmark macro metric: first, \textbf{Strict \texttt{\textbackslash boxed\{\}}}, marking every truncated trajectory without \texttt{\textbackslash boxed\{\}} incorrect; and second, \textbf{Strict EOS}, marking every 32K-truncated trajectory incorrect regardless of \texttt{\textbackslash boxed\{\}}. As shown in Table~\ref{tab:app_strict}, all main findings remain intact. First, \textbf{$100\%$ of iso-FLOPs accuracy rankings are preserved}, with untied models leading by $+1.84\%$ to $+6.43\%$ under Strict \texttt{\textbackslash boxed\{\}} and $+1.78\%$ to $+6.49\%$ under Strict EOS. Second, flip shares $\Delta_{\mathrm{flip}}/\Delta\bar{L}$ reach $61.7\%$ to $412.9\%$ under Strict \texttt{\textbackslash boxed\{\}} and $64.7\%$ to $371.6\%$ under Strict EOS, exceeding $60\%$ in all $13/13$ pairs. Third, compute-scaling pairs retain highly significant common-correct shortening of $7.7\%$ to $21.2\%$, while iso-FLOPs pairs continue to confer no unique advantage to weight sharing.

\begin{table}[h]
  \caption{Strict-grading sensitivity analysis across all $13$ comparisons under the unified 6-benchmark macro average, using the abbreviations of Table~\ref{tab:app_quad}, for \textbf{Strict \texttt{\textbackslash boxed\{\}}} and \textbf{Strict EOS}, reporting macro accuracy change, flip contribution $\Delta_{\mathrm{flip}}$ as \% of $\Delta\bar{L}$, and matched common-correct change with two-sided bootstrap $p$-value. Light blue marks iso-FLOPs pairs.}
  \label{tab:app_strict}
  \centering
  \tablesize
  \nicetable
  \setlength{\tabcolsep}{3.2pt}
  \resizebox{\textwidth}{!}{%
  \begin{tabular}{lrrrrrr}
    \toprule
    \rowcolor{tblhead}
    & \multicolumn{3}{c}{\textbf{Strict \texttt{\textbackslash boxed\{\}} (No-\texttt{\textbackslash boxed\{\}} Trunc.\ = Wrong)}} & \multicolumn{3}{c}{\textbf{Strict EOS (All 32K Trunc.\ = Wrong)}} \\
    \cmidrule(lr){2-4}\cmidrule(lr){5-7}
    \rowcolor{tblhead}
    \textbf{Comparison ($A\!\rightarrow\!B$)} & \textbf{Macro Acc ($\Delta$)} & \textbf{$\Delta_{\mathrm{flip}}$ (\%)} & \textbf{C$\rightarrow$C ($p$)} & \textbf{Macro Acc ($\Delta$)} & \textbf{$\Delta_{\mathrm{flip}}$ (\%)} & \textbf{$\mathrm{CC}_{\mathrm{EOS}}$ ($p$)} \\
    \midrule
    \rowcolor{tbluntie}
    Nanbeige Sh $\rightarrow$ Exp & 59.70$\rightarrow$61.54 ({\color{posgreen}$+1.84$}) & $-149$ (412.9\%) & $+3.0\%$ (0.005) & 58.46$\rightarrow$60.24 ({\color{posgreen}$+1.78$}) & $-134$ (371.6\%) & $+2.9\%$ (0.007) \\
    \rowcolor{tbluntie}
    Inkling Sh $\rightarrow$ Exp & 43.22$\rightarrow$47.51 ({\color{posgreen}$+4.29$}) & $-485$ (131.9\%) & $-0.2\%$ (0.915) & 42.29$\rightarrow$46.49 ({\color{posgreen}$+4.20$}) & $-474$ (129.1\%) & $-0.4\%$ (0.799) \\
    \rowcolor{tbluntie}
    Ouro-1.4B Sh $\rightarrow$ Exp & 25.85$\rightarrow$28.54 ({\color{posgreen}$+2.69$}) & $-411$ (87.9\%) & $-1.2\%$ (0.624) & 24.64$\rightarrow$27.10 ({\color{posgreen}$+2.46$}) & $-392$ (83.8\%) & $-2.8\%$ (0.239) \\
    \rowcolor{tbluntie}
    Ouro-2.6B Sh $\rightarrow$ Exp & 41.63$\rightarrow$45.64 ({\color{posgreen}$+4.01$}) & $-397$ (90.0\%) & $-2.5\%$ (0.089) & 40.40$\rightarrow$44.20 ({\color{posgreen}$+3.80$}) & $-398$ (90.1\%) & $-2.7\%$ (0.068) \\
    \midrule
    Qwen3-4B Van $\rightarrow$ LR Sh & 22.17$\rightarrow$28.64 ({\color{posgreen}$+6.47$}) & $-659$ (99.4\%) & $-10.9\%$ ($<10^{-4}$) & 21.16$\rightarrow$27.56 ({\color{posgreen}$+6.39$}) & $-734$ (110.7\%) & $-7.7\%$ (0.003) \\
    \rowcolor{tbluntie}
    Qwen3-4B LR Sh $\rightarrow$ Grow & 28.64$\rightarrow$35.07 ({\color{posgreen}$+6.43$}) & $-794$ (79.0\%) & \textbf{{\color{accentblue}$-7.8\%$ (0.0004)}} & 27.56$\rightarrow$34.05 ({\color{posgreen}$+6.49$}) & $-808$ (80.4\%) & \textbf{{\color{accentblue}$-7.6\%$ (0.0002)}} \\
    Qwen3-4B Van $\rightarrow$ LR Grow & 22.17$\rightarrow$35.07 ({\color{posgreen}$+12.89$}) & $-1{,}568$ (94.0\%) & $-17.0\%$ ($<10^{-4}$) & 21.16$\rightarrow$34.05 ({\color{posgreen}$+12.88$}) & $-1{,}625$ (97.4\%) & $-16.0\%$ ($<10^{-4}$) \\
    \midrule
    Qwen3.5-2B Van $\rightarrow$ LR Sh & 24.05$\rightarrow$34.56 ({\color{posgreen}$+10.51$}) & $-1{,}414$ (74.5\%) & $-20.0\%$ ($<10^{-4}$) & 23.29$\rightarrow$33.41 ({\color{posgreen}$+10.12$}) & $-1{,}473$ (77.7\%) & $-19.0\%$ ($<10^{-4}$) \\
    \rowcolor{tbluntie}
    Qwen3.5-2B LR Sh $\rightarrow$ Grow & 34.56$\rightarrow$37.62 ({\color{posgreen}$+3.05$}) & $-248$ (103.4\%) & $-1.4\%$ (0.427) & 33.41$\rightarrow$36.50 ({\color{posgreen}$+3.08$}) & $-248$ (103.1\%) & $-1.8\%$ (0.335) \\
    Qwen3.5-2B Van $\rightarrow$ LR Grow & 24.05$\rightarrow$37.62 ({\color{posgreen}$+13.57$}) & $-1{,}666$ (78.0\%) & $-21.2\%$ ($<10^{-4}$) & 23.29$\rightarrow$36.50 ({\color{posgreen}$+13.20$}) & $-1{,}723$ (80.6\%) & $-21.1\%$ ($<10^{-4}$) \\
    Qwen3.5-2B Van $\rightarrow$ GLM Sh & 24.05$\rightarrow$26.74 ({\color{posgreen}$+2.69$}) & $-381$ (61.7\%) & $-8.9\%$ (0.0004) & 23.29$\rightarrow$25.82 ({\color{posgreen}$+2.53$}) & $-400$ (64.7\%) & $-7.8\%$ (0.002) \\
    \rowcolor{tbluntie}
    Qwen3.5-2B GLM Sh $\rightarrow$ Grow & 26.74$\rightarrow$29.36 ({\color{posgreen}$+2.62$}) & $-249$ (114.2\%) & $-4.6\%$ (0.051) & 25.82$\rightarrow$28.43 ({\color{posgreen}$+2.61$}) & $-288$ (131.6\%) & $-3.7\%$ (0.127) \\
    Qwen3.5-2B Van $\rightarrow$ GLM Grow & 24.05$\rightarrow$29.36 ({\color{posgreen}$+5.31$}) & $-688$ (82.1\%) & $-12.5\%$ ($<10^{-4}$) & 23.29$\rightarrow$28.43 ({\color{posgreen}$+5.14$}) & $-717$ (85.7\%) & $-12.0\%$ ($<10^{-4}$) \\
    \bottomrule
  \end{tabular}%
  }
\end{table}

\begin{figure}[h]
  \centering
  \includegraphics[width=0.98\textwidth]{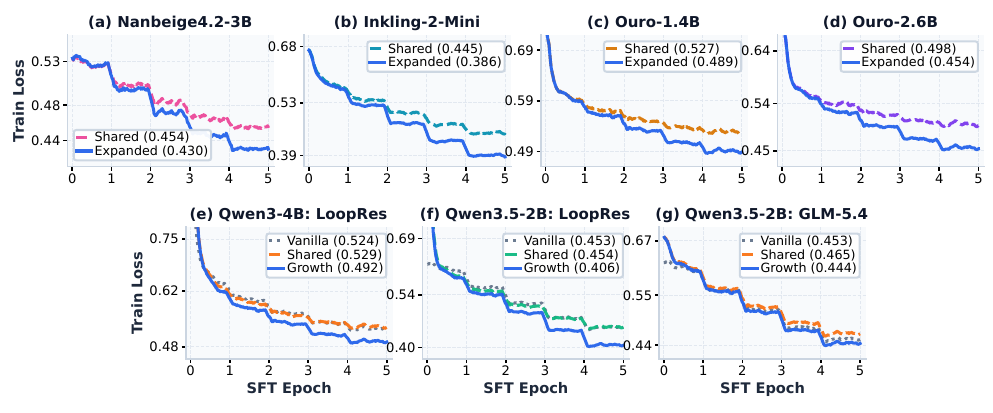}
  \caption{Smoothed training cross-entropy loss across all six open-weight base models over $5$ epochs of SFT, with final epoch-$5$ smoothed loss shown in each legend.}
  \label{fig:app_loss}
\end{figure}

\paragraph{Training loss convergence.}
Figure~\ref{fig:app_loss} plots smoothed training cross-entropy loss across all $5$ epochs for all $16$ fine-tuning runs across all six base models, spanning $525$ steps for dense and hybrid models and $2{,}045$ steps for Inkling-2-Mini. Two consistent patterns emerge. First, all seven iso-FLOPs pairs begin from identical step-$1$ training loss, corroborating the pre-SFT forward-equivalence audit in Table~\ref{tab:init_audit}, and diverge after epoch~$1$, with untied Expanded and Growth models reaching lower final training loss across all $7/7$ panels. Second, across all three Method~2 retrofits, untied Growth consistently attains the lowest final training loss, aligning with its higher downstream reasoning accuracy in Tables~\ref{tab:m1_main}--\ref{tab:m2_main}.

\end{document}